\documentclass{article}

\usepackage[T1]{fontenc}
\usepackage[utf8]{inputenc}
\usepackage{microtype}
\usepackage{graphicx}
\usepackage{booktabs}
\usepackage{tabularx}
\usepackage{colortbl}
\usepackage{tikz}
\usepackage{enumitem}
\usepackage[hyperfootnotes=false]{hyperref}
\usepackage[preprint]{arxiv_preprint}
\usepackage{xurl}
\usepackage{amsmath,amssymb}

\makeatletter
\renewcommand{\Notice@String}{\textit{Preprint.}}
\makeatother

\definecolor{charcoal}{HTML}{232733}
\definecolor{cprimary}{HTML}{56739C}
\definecolor{crose}{HTML}{B55660}
\definecolor{bluerow}{HTML}{F5F7FB}
\definecolor{sumrow}{HTML}{EDF1F7}
\definecolor{pillbg}{HTML}{EEF2F8}

\newcommand{\tstrut}{\rule{0pt}{2.14ex}}
\newcommand{\bstrut}{\rule[-0.60ex]{0pt}{0pt}}
\newcommand{\normPill}[1]{\tikz[baseline=-0.54ex]\node[fill=pillbg, draw=cprimary!24, line width=0.3pt, rounded corners=1.8pt, minimum width=18pt, inner xsep=2.4pt, inner ysep=0.55pt, font=\fontsize{7.4}{8.6}\selectfont\bfseries, text=charcoal]{#1};}
\newcommand{\basePill}[1]{\tikz[baseline=-0.54ex]\node[fill=pillbg, draw=cprimary!26, line width=0.3pt, rounded corners=1.8pt, minimum width=24pt, inner xsep=2.4pt, inner ysep=0.55pt, font=\fontsize{7.4}{8.6}\selectfont\bfseries, text=charcoal]{#1};}
\newcommand{\hiPill}[1]{\tikz[baseline=-0.54ex]\node[fill=cprimary!15, draw=cprimary!48, line width=0.35pt, rounded corners=1.8pt, minimum width=24pt, inner xsep=2.4pt, inner ysep=0.55pt, font=\fontsize{7.4}{8.6}\selectfont\bfseries, text=cprimary!85!black]{#1};}

\newcolumntype{C}[1]{>{\hsize=#1\hsize\centering\arraybackslash}X}

\icmltitlerunning{Weight Averaging Silently Drops Exclusive Knowledge}

\begin{document}

\twocolumn[
  \icmltitle{Weight Averaging Silently Drops Exclusive Knowledge: \texorpdfstring{\\}{ }%
    Retention and Allocation in Language Model Merging}

  \begin{icmlauthorlist}
  \icmlauthor{Jinyu Tian}{buaa}
  \icmlauthor{Tianlin Zhang}{ucas}
  \icmlauthor{Chenchen Liu}{buaa}
  \icmlauthor{Yongchuan Zhu}{buaa}
\end{icmlauthorlist}

\icmlaffiliation{buaa}{Beihang University}
\icmlaffiliation{ucas}{University of Chinese Academy of Sciences}

  \icmlkeywords{Model Merging, Weight Averaging, Factual Knowledge Retention, Exposure Allocation, Evaluation Calibration, Language Models}

  \vskip 0.17in
]

\printAffiliationsAndNotice{}

\hypersetup{
  pdftitle={Weight Averaging Silently Drops Exclusive Knowledge: Retention and Allocation in Language Model Merging},
  pdfsubject={Preprint},
  pdfcreator={},
  pdfproducer={}
}

\begin{abstract}
Does weight averaging of fine-tuned language models genuinely combine each parent's specialized knowledge, or does it preserve shared capabilities while quietly erasing branch-exclusive facts? We investigate this retention asymmetry, where flat loss barriers and strong overall scores mask selective forgetting: a merged Llama-3-8B checkpoint beats both parents on aggregate candidate-strip accuracy while losing $33\text{--}49\%$ of parent-exclusive items. We introduce \textbf{MergeWorld}, a controlled environment with exact fact-level provenance, paired with controlled OLMo-2-1B interventions and five $1.5\mathrm{B}\text{--}8\mathrm{B}$ fine-tuned merges. Across controlled and real merges, we uncover pervasive \textbf{Silent Exclusive-Fact Loss}: equal-weight averaging retains only $29\text{--}47\%$ of branch-exclusive facts in MergeWorld, a selective drop that aggregate storing-parent loss cannot quantify or localize, whereas thresholded per-fact $\Delta\mathrm{NLL}$ screens individual lost facts. Fixed-setting TIES fails to rescue concentrated facts post hoc, yet pre-merge training obeys an \textbf{Allocation Law}: splitting a fixed per-fact exposure budget equally across branches lifts MergeWorld retention from $23\text{--}29\%$ to $69\text{--}98\%$ and OLMo-2-1B retention by $+28$ to $+32$ percentage points. Mechanistic tests show that weight dilution and drift interference erode singly-stored facts, while concave single-branch dose response converts split exposures into dilution-resistant dual-branch storage. Overall, weight averaging acts as a consensus filter that favors shared capabilities over unique facts, requiring pre-merge exposure allocation when training is controllable and scale-invariant, fact-level auditing on fixed checkpoints.
\end{abstract}

\section{Introduction}
\label{sec:intro}

Averaging checkpoints fine-tuned from a shared base combines capabilities at single-model inference cost \citep{wortsman2022soups}, with task-vector methods combining or sparsifying updates before fusion \citep{ilharco2023taskarith,yadav2023ties,yu2023dare}. Merging studies evaluate fusion via interpolation loss barriers \citep{frankle2020lmc,entezari2022permutation,ainsworth2023gitrebasin} and aggregate scores \citep{wortsman2022soups,yadav2023ties}. Yet controlled fusion experiments reveal a sharp retention asymmetry, preserving shared examples or visual cues far better than branch-specific ones \citep{zaman2024fuse,hess2025forgetting}. Does a merged language model that scores well on standard benchmarks genuinely unite its parents' specialized knowledge, or do aggregate checks conceal systematic forgetting of parent-exclusive facts?

\begin{figure*}[!t]
\centering
\includegraphics[width=\textwidth,trim={15.0 14.8 14.8 15.0},clip]{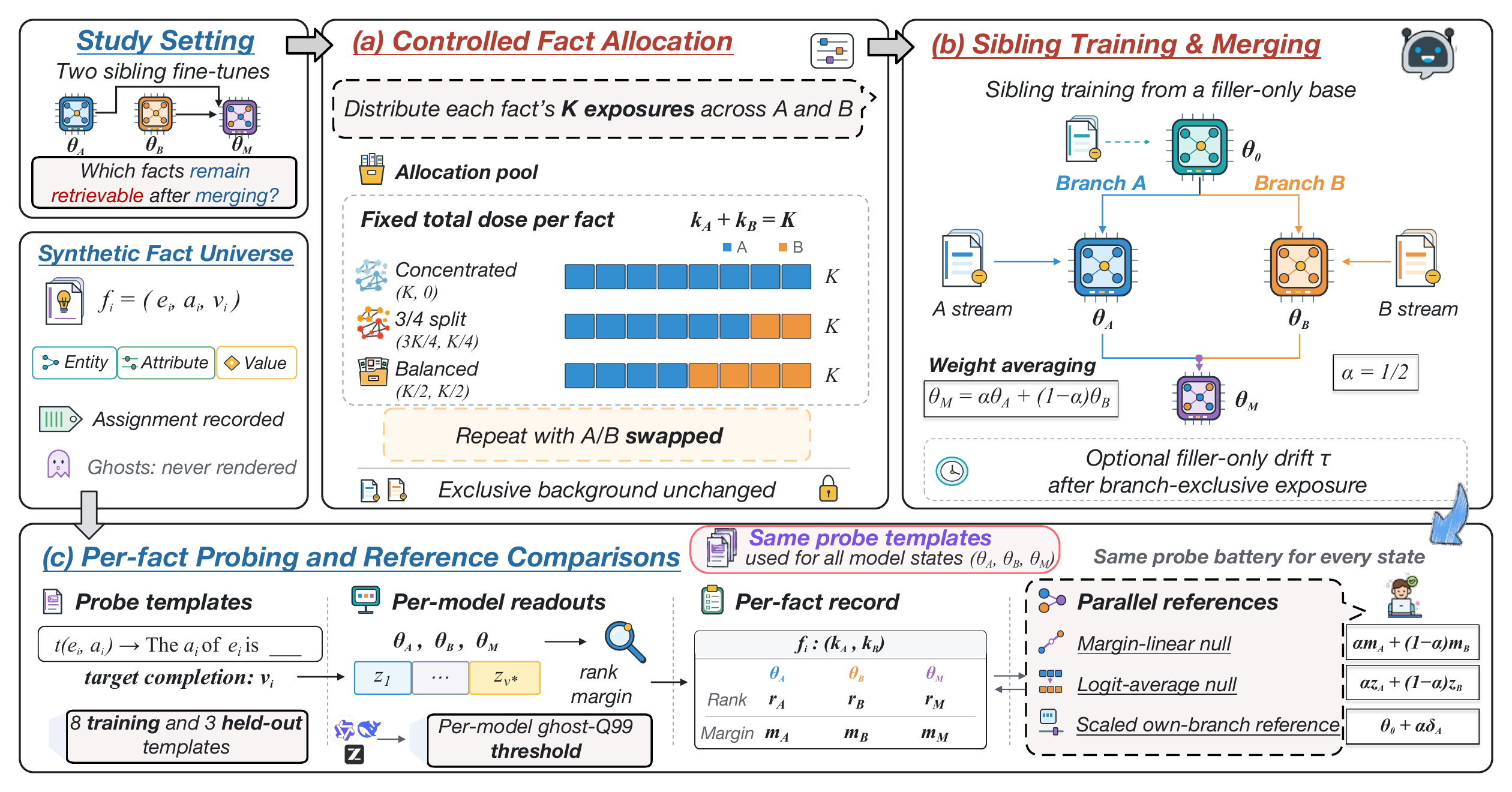}
\caption{\textbf{MergeWorld} isolates pre-merge exposure allocation and post-exposure drift under weight averaging. \textbf{(a)} Each fact $f_i = (e_i, a_i, v_i)$ receives budget $K$ split across branches as $(K, 0)$, $(3K/4, K/4)$, or $(K/2, K/2)$ with A/B mirrors. \textbf{(b)} Branches A and B fork from $\theta_0$, undergo filler drift $\tau$, and combine via $\theta_M = \alpha\theta_A + (1-\alpha)\theta_B$. \textbf{(c)} Training and held-out templates evaluate $\theta_A, \theta_B, \theta_M$ against ghost-$q_{99}$ thresholds and parallel references.}
\label{fig:mergeworld}
\end{figure*}

Consider merging Llama-3-8B Instruct and MAmmoTH2 by equal-weight averaging. In aggregate, the merged checkpoint outperforms both parents on anchored candidate-strip accuracy and sits smoothly between them in free generation, suggesting successful fusion. Stratifying the same probes by parent competence, however, exposes severe selective loss: the merge retains $97\%$ of items solved by both parents, yet drops $33\text{--}49\%$ of items known exclusively to one parent.

This blind spot reflects a structural tension between global loss geometry and fact-level retrieval. Models sharing an early trajectory or aligned modulo permutations exhibit low aggregate interpolation barriers \citep{frankle2020lmc,ainsworth2023gitrebasin}, yet factual recall in Transformers relies on localized computations \citep{meng2022rome} distinct from raw memorization \citep{allenzhu2023physics}. Equal-weight averaging halves each branch's update while adding drift from a sibling that never saw the fact, eroding fact retrieval without raising aggregate validation loss.

We characterize this failure mode as \textbf{Silent Exclusive-Fact Loss}, which likely stems from zero-drift weight dilution compounded by drift-induced interference. Motivated by how client partitioning alters memorization under federated averaging \citep{thakkar2021understanding}, we hypothesize that under concave single-branch dose response, pre-merge training obeys an \textbf{Allocation Law}: splitting a fixed per-fact exposure budget across branches before fusion turns fragile single-branch updates into dilution-resistant dual-branch storage that fixed-setting post-hoc pruning cannot recover.

Prior work combines or sparsifies post-hoc task vectors \citep{ilharco2023taskarith,yadav2023ties,yu2023dare}, observes selective retention in controlled text and continual-learning vision setups \citep{zaman2024fuse,hess2025forgetting}, and notes that merged memory modules trail joint retraining \citep{quek2026memo}. Yet prior studies do not jointly control per-fact exposures and post-exposure drift to isolate dilution from interference, test fixed-budget pre-merge allocation, or calibrate cross-checkpoint residuals against logit rescaling.

To bridge this gap, we introduce \textbf{MergeWorld} (Section~\ref{sec:mergeworld}, Figure~\ref{fig:mergeworld}), assigning exact exposure histories across shared, exclusive, and never-rendered ghost facts for sibling branches. Pairing MergeWorld across $30\mathrm{M}\text{--}274\mathrm{M}$ scales with controlled OLMo-2-1B interventions and five $1.5\mathrm{B}\text{--}8\mathrm{B}$ public open-weight merges, we establish three main findings across synthetic and real merges:
\begin{enumerate}[label=\textbf{\arabic*)}, leftmargin=*, itemsep=2pt, topsep=2.5pt, parsep=0pt]
\item \textbf{Silent Exclusive-Fact Loss Is Pervasive:} Equal-weight merging retains only $29\text{--}47\%$ of branch-exclusive facts in MergeWorld as dilution compounds with drift interference, and selective loss holds across all ten branches of five $1.5\mathrm{B}\text{--}8\mathrm{B}$ merges. Thresholded per-fact $\Delta\mathrm{NLL}$ flags $70\text{--}81\%$ of lost facts at $4\text{--}12\%$ false alarms where aggregate storing-parent loss misses fact-level damage.
\item \textbf{Pre-Merge Allocation Rescues Exclusive Facts:} Splitting a fixed per-fact budget equally lifts unconditional MergeWorld retention from $23\text{--}29\%$ to $69\text{--}98\%$, surpassing fixed-density TIES across all allocation arms and approaching equal-budget joint training, while raising OLMo-2-1B retention by $+28$ to $+32$ percentage points under candidate-strip and open-generation probes.
\item \textbf{Base Depth and Logit Scale Govern Audits:} Scaling base tokens fourfold restores $274\mathrm{M}$ exclusive retention from $1\%$ to $33\text{--}53\%$, tracing apparent scale collapse to base undertraining, while per-model scale normalization eliminates temperature-rescaling sign flips across synthetic and public open-weight merges.
\end{enumerate}

Ultimately, our findings recast weight averaging from an approximate union of parent capabilities into a consensus filter that preserves shared representations while eroding singly-stored facts, requiring pre-merge exposure allocation when training is controllable and scale-invariant, fact-level auditing on existing fixed checkpoints.

\section{MergeWorld}
\label{sec:mergeworld}

Isolating why exclusive knowledge vanishes under weight averaging and whether pre-merge allocation prevents that loss requires controlling branch provenance, per-fact exposure counts, and unseen-fact baselines across four disjoint counterfactual fact pools. Claude assisted with coding.

\subsection{Fact Pools and Training}
\label{sec:fact-pools}

Each synthetic fact is an entity-attribute-value triple $f_i = (e_i, a_i, v_i)$ over an $8{,}192$-token vocabulary mixed among $200{,}000$ filler entities, placing target $v_i$ as a single sentence-final token among $1{,}024$ candidates. Four disjoint pools rule out competing explanations: $6{,}000$ shared facts seen by both branches rule out indiscriminate collapse, two difficulty-balanced $6{,}000$-fact exclusive pools for Branches A and B probe single-parent retention alongside a $6{,}000$-fact allocation pool in Section~\ref{sec:allocation} and Figure~\ref{fig:mergeworld}a, and $2{,}000$ never-rendered ghost facts calibrate chance guessing and logit-scale shifts. Eight training templates measure storage and three held-out templates test phrasing transfer.

We train a $29.6\mathrm{M}$-parameter eight-layer decoder Transformer with hidden size $512$ via bfloat16 AdamW. A shared base $\theta_0$ trains for $300\mathrm{M}$ tokens on filler text and shared facts. Branches A and B fork from $\theta_0$ with full optimizer state, each learning $6{,}000$ exclusive facts at exposure count $K$ mixed one-to-one with filler at a constant post-warmup learning rate of $3 \times 10^{-4}$ before drifting on pure filler across $\tau \in [0, 200\mathrm{M}]$ tokens. Across $K \in \{128, 64\}$, we run $n = 9$ independent seeds as primary experimental units.

\subsection{Survival Readouts}
\label{sec:readouts}

At drift $\tau$ and weight $\alpha \in \{0.25, 0.5, 0.75\}$, linear averaging forms $\theta_M(\alpha, \tau) = \alpha\theta_A(\tau) + (1-\alpha)\theta_B(\tau)$, indexed by storing-branch weight $w_{\mathrm{own}}$ equal to $\alpha$ on Branch A facts and $1-\alpha$ on Branch B facts. For fact $f$ with target $v^*$ and prompt $t_f$ under template $t \in T$, denoting candidate logits by $z_{\theta}(t_f)$, we score template-mean top-1 margin $m(f; \theta)$ against $\theta$'s ghost-$99\text{th}$ percentile $q_{99}(\theta)$:
\begin{align}
m(f; \theta) &= \frac{1}{|T|} \sum_{t \in T} \bigl(z_{\theta, v^*}(t_f) - \max_{v \neq v^*} z_{\theta, v}(t_f)\bigr), \nonumber \\
\mathrm{Surv}(f; \theta) &= \mathbb{I}\bigl[m(f; \theta) \ge q_{99}(\theta)\bigr]. \label{eq:surv}
\end{align}
Thresholding at $q_{99}(\theta)$ enforces a $1\%$ false-positive floor and invariance to positive per-model logit rescaling, with rank and log-odds variants verified in Appendix~\ref{app:protocols}. Drift audits average $\mathrm{Surv}(f; \theta_M)$ over the $\tau = 0$ endpoint-surviving cohort $F_{\mathrm{live}}$ to isolate merge erosion, whereas allocation runs evaluate all $6{,}000$ assigned facts unconditionally so exposure splits cannot shift denominators.

\subsection{Reference Baselines}
\label{sec:baselines}

Writing $\delta_A(\tau) = \theta_A(\tau) - \theta_0$ (Branch B symmetric), we compare three readouts on $f \in E_A$ at $(\alpha, \tau)$:
\begin{align}
m_{\mathrm{lin}}(f) &= \alpha m(f; \theta_A) + (1-\alpha) m(f; \theta_B), \nonumber \\
m_{\mathrm{dis}}(f) &= m(f; \theta_0 + \alpha\delta_A), \nonumber \\
m_{\mathrm{meas}}(f) &= m\bigl(f; \theta_M(\alpha, \tau)\bigr). \label{eq:readouts}
\end{align}
Here $m_{\mathrm{lin}}$ interpolates endpoint margins, $m_{\mathrm{dis}}$ isolates pure weight dilution without Branch B's update, and $m_{\mathrm{meas}} - m_{\mathrm{dis}}$ on $F_{\mathrm{live}}$ isolates cross-branch interference. Two validity boundaries apply: pure dilution pushes survival of $m_{\mathrm{dis}}$ below $0.5$ in five of six baseline seeds so sub-$0.5$ merge survival requires comparing against $m_{\mathrm{dis}}$, and additive residuals $D_{\mathrm{dis}} = m_{\mathrm{meas}} - m_{\mathrm{dis}}$ vary under checkpoint logit rescaling, motivating scale-normalized $D_{\mathrm{mul}}$ in Section~\ref{sec:calibration}.

\section{Silent Exclusive-Fact Loss}
\label{sec:silent-loss}

We first quantify branch-exclusive erosion across mixing weights and post-exposure drift, separate weight dilution from cross-branch interference, and test per-fact screening where midpoint loss barriers fail.

\begin{figure*}[!t]
\centering
\includegraphics[width=\textwidth]{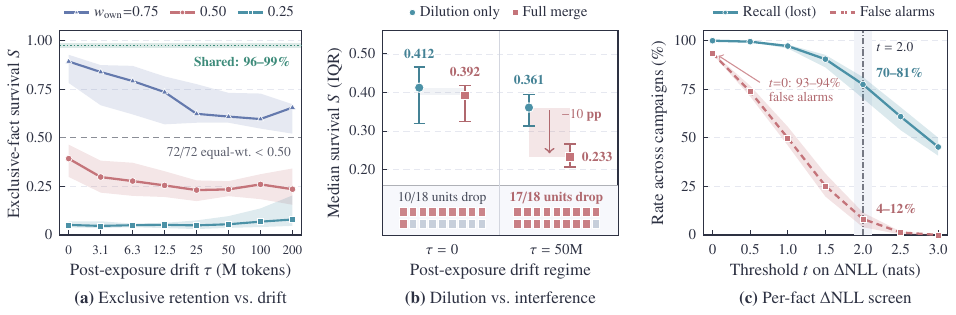}
\caption{Equal-weight merging erodes over half of branch-exclusive facts via dilution and drift interference, while per-fact $\Delta\mathrm{NLL}$ screens lost facts. \textbf{(a)} Median and cross-run range of exclusive survival $S$ across drift $\tau$ by storing weight $w_{\mathrm{own}}$ versus shared retention. \textbf{(b)} Median and IQR survival across $18$ branch units comparing pure dilution $\theta_0 + 0.5\delta_{\mathrm{own}}$ with the full merge at $\tau \in \{0, 50\mathrm{M}\}$, with unit drop tiles below. \textbf{(c)} Pooled lost-fact recall and survivor false alarms across $144$ cells with three-campaign bands over threshold $t$.}
\label{fig:silent-loss}
\end{figure*}

\subsection{Selective Fact Loss}
\label{sec:selective-loss}

Equal-weight averaging erodes exclusive knowledge prior to drift. At $\tau = 0$ and $\alpha = 0.5$, merging retains only $29.4\text{--}47.2\%$ of endpoint-surviving exclusive facts, staying strictly below $50\%$ across all $72/72$ run-by-drift pairs and $144/144$ branch cells in Figure~\ref{fig:silent-loss}a (per-seed trajectories in Appendix~\ref{app:protocols}). Retention drops steeply with storing weight $w_{\mathrm{own}}$, from $46\text{--}95\%$ at $w_{\mathrm{own}} = 0.75$ to $2\text{--}23\%$ at $w_{\mathrm{own}} = 0.25$. Second-universe controls confirm selectivity: dual-stored shared facts survive at $96\text{--}99\%$, and matched-dose plus filler-only-base controls rule out total-exposure and base-history confounds at $82\text{--}97\%$ dual-stored versus $19\text{--}40\%$ singly-stored survival, aligning in direction with selective sample memorization \citep{zaman2024fuse} and continual-learning cue retention \citep{hess2025forgetting}.

\subsection{Dilution and Interference}
\label{sec:dilution-interference}

Evaluating $\theta_0 + \alpha\delta_{\mathrm{own}} + \beta\delta_{\mathrm{foreign}}$ across all $18$ seed-by-branch units in Figure~\ref{fig:silent-loss}b separates dilution from interference. At $\tau = 0$, halving the own update alone at $\alpha = 0.5, \beta = 0$ lowers median survival to $0.412$, matching the full merge at $0.392$ with near-chance $10/18$ unit splits, so initial loss stems almost entirely from weight dilution. At $\tau = 50\mathrm{M}$, pure dilution retains $0.361$ whereas adding the foreign branch drops median survival to $0.233$, reducing retention in $17/18$ units by a $10$-point median and worsening ghost-normalized margins in $9/9$ runs for $\tau \ge 50\mathrm{M}$.

Two counterfactual controls isolate interference sources and rule out global rescaling. First, merging Branch A with a filler-only twin $B'$ trained on the same filler stream without foreign facts recovers most of the drift penalty: foreign-fact learning lowers survival in $6/6$ seed-by-drift cells by $0.8\text{--}9.5$ percentage points, whereas generic filler drift from $B'$ has unstable sign. Second, scaling combined task vectors via $\theta_0 + \lambda(\delta_A + \delta_B)$ \citep{ilharco2023taskarith} never restores parent recall, peaking at $26\text{--}55\%$ near $\lambda \in [0.5, 0.75]$ before collapsing to $1\text{--}28\%$ for $\lambda \ge 1$. Holding Branch A at full strength via $\theta_A + 0.5\delta_B$ still cuts $\tau = 50\mathrm{M}$ retention to $16\text{--}41\%$, confirming genuine interference.

\subsection{Per-Fact Screening}
\label{sec:screening}

Midpoint loss-barrier diagnostics motivated by linear mode connectivity \citep{frankle2020lmc} largely fail to flag this collapse: at $\alpha = 0.5$, relative filler-loss barriers stay non-positive in $17/24$ Campaign 1 cells with median $-0.040$ and in $24/24$ Campaign 2 cells from $-0.128$ to $-0.038$, with endpoint-mean fact-loss barriers behaving similarly. Aggregate storing-parent loss worsens by $+1.53$ to $+3.51$ nats across $144/144$ cells, yet correlates only moderately with lost-fact share at $r = 0.47$, and $53$ cell pairs within $\pm 0.15$ nats differ by $20\text{--}26$ percentage points in lost facts. Writing $\mathrm{NLL}_M(f)$ and $\mathrm{NLL}_{\mathrm{own}}(f)$ for target negative log-likelihood under $\theta_M$ and $\theta_{\mathrm{own}}$, we screen individual facts:
\begin{equation}
\Delta\mathrm{NLL}(f) = \mathrm{NLL}_{M}(f) - \mathrm{NLL}_{\mathrm{own}}(f) > t. \label{eq:dnll}
\end{equation}

In Figure~\ref{fig:silent-loss}c, lost facts exhibit far larger loss increases than surviving facts at $2.6\text{--}3.0$ versus $0.9\text{--}1.1$ nats. Because weight dilution slightly raises target loss on most exclusive facts, unthresholded sign checks at $t = 0$ trigger false alarms on $93\text{--}94\%$ of survivors. Freezing $t = 2.0$ nats recalls $70\text{--}81\%$ of lost facts at $4\text{--}12\%$ false alarms and transfers without retuning to Universe 2 at $82\text{--}92\%$ recall and $91\text{--}100\%$ precision; see Appendix~\ref{app:screening}. Two operational boundaries apply: threshold $t$ requires domain canary calibration and drops to $44\text{--}60\%$ recall on disjoint held-out paraphrases, and Equation~\ref{eq:dnll} requires storing-parent access as an operator-side pre-deployment audit screen.

\section{The Allocation Law}
\label{sec:allocation}

Because weight dilution and drift interference target singly-stored facts, we test whether splitting a fixed per-fact exposure budget across branches before merging rescues retention across MergeWorld and billion-scale OLMo-2-1B.

\begin{figure*}[!t]
\centering
\includegraphics[width=\textwidth]{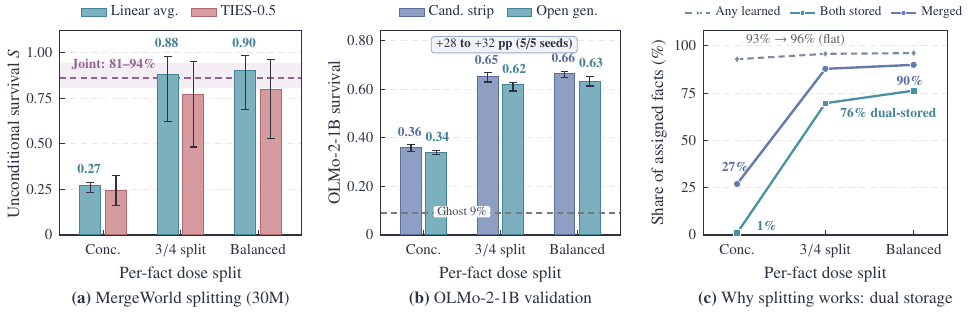}
\caption{Splitting a fixed per-fact exposure budget across branches before merging turns fragile single-branch updates into dilution-resistant dual-branch storage. \textbf{(a)} Mean and six-unit range of unconditional survival across $2{,}000$ mirror-pooled MergeWorld facts per arm at $K \in \{128, 256\}$ for linear averaging, fixed-density TIES ($0.5$), and equal-budget joint training. \textbf{(b)} Mean and five-seed range of OLMo-2-1B survival under candidate-strip and held-out open generation. \textbf{(c)} Pooled $12{,}000$-fact storage conversion across splits.}
\label{fig:allocation}
\end{figure*}

\subsection{Fixed-Dose Splitting}
\label{sec:fixed-dose}

We partition MergeWorld's $6{,}000$-fact allocation pool into three mirror-balanced exposure splits at fixed per-fact budgets $K \in \{128, 256\}$ over three independent seeds, scoring $2{,}000$ assigned facts unconditionally per split arm over six seed-by-dose units in Figure~\ref{fig:allocation}a. Concentrating all $K$ exposures in one branch leaves equal-weight linear averaging at $23.4\text{--}28.6\%$ survival, or $26.9\%$ pooled across $12{,}000$ facts. Asymmetric $3K/4, K/4$ splitting lifts merged survival to $62.0\text{--}98.0\%$, and balanced $K/2, K/2$ splitting reaches $68.6\text{--}98.3\%$, or $90.0\%$ pooled, holding strictly across $6/6$ units on training and held-out templates. We term this fixed-budget advantage the \textbf{Allocation Law}.

Three matched-denominator baselines rule out budget starvation, fixed-density pruning, and centralized penalties. Doubling concentrated dose from $K = 128$ to $256$ caps survival at $27.1\text{--}28.6\%$, well below half-dose balanced splitting. Applying TIES \citep{yadav2023ties} at fixed density $0.5$ to the same checkpoints retains $16.1\text{--}32.5\%$ on concentrated facts and trails linear averaging across all $12/12$ asymmetric and balanced split cells at $48.3\text{--}95.2\%$ and $52.7\text{--}96.4\%$. Centralized joint training on the union stream at budget $K$ retains $80.5\text{--}94.2\%$, which balanced two-branch merging matches or exceeds in $4/6$ units, approaching centralized retention across asynchronous branches.

\subsection{Billion-Scale Validation}
\label{sec:1b-validation}

Applying the identical three-split design with disjoint cross-branch renderings across $2{,}400$ synthetic facts during continued training of a $1\mathrm{B}$ base checkpoint from the OLMo 2 family \citep{olmo2025} over five seeds ($800$ mirror-pooled facts per arm per seed) confirms transfer in Figure~\ref{fig:allocation}b. Against an $8\text{--}10\%$ ghost floor, candidate-strip survival rises from $34.4\text{--}37.1\%$ concentrated to $62.9\text{--}66.7\%$ on the $3/4$ split and $64.7\text{--}67.3\%$ balanced, a $+29.1$ to $+32.3$ percentage-point paired gain on $5/5$ seeds. Candidate-free greedy open generation on held-out phrasings reproduces the full ordering, rising from $33.1\text{--}34.8\%$ to $61.2\text{--}65.2\%$ for $+27.7$ to $+31.2$ percentage points of paired gain across all five independent generator seeds.

\subsection{Dual-Storage Mechanism}
\label{sec:mechanism}

Endpoint storage factorization in Figure~\ref{fig:allocation}c shows that splitting exposure does not expand total pre-merge learning, which stays nearly flat from $93.0\%$ concentrated to $96.2\%$ balanced ($82\text{--}97\%$ versus $84\text{--}100\%$ per cell), whereas dual-branch storage jumps sharply from $0.9\%$ to $76.3\%$. Conditional on storage, equal-weight merging retains $87\text{--}100\%$ of dual-stored facts versus $26\text{--}31\%$ of singly-stored facts ($71\text{--}82\%$ versus $36\text{--}42\%$ on OLMo-2-1B). Because single-branch factual acquisition exhibits concave diminishing returns ($82\text{--}88\%$ at $K/2$ versus $90\text{--}94\%$ at $K$ on OLMo-2-1B), halving per-branch exposure converts fragile single-branch updates into dilution-resistant dual-branch storage, while sub-threshold facts also revive at $27.7\text{--}27.9\%$ on split arms versus $4.6\%$ concentrated via convex margin boosts under distinct branch runner-up tokens.

\begin{table}[!t]
\caption{Output-ensemble decomposition of the $+63.1$-point merge gain $\Delta_M$ across $12{,}000$ pooled MergeWorld facts per arm under Equation~\ref{eq:decomp} (weight-space deficit $d_E = S_E - S_M$ in pp).}
\label{tab:ensemble-decomp}
\centering
\color{charcoal}
\small
\begingroup
\setlength{\tabcolsep}{2.1pt}
\setlength{\aboverulesep}{0pt}
\setlength{\belowrulesep}{0pt}
\renewcommand{\arraystretch}{1.07}
\begin{tabularx}{\columnwidth}{>{\kern2pt}l C{1.00} C{0.92} C{0.98} C{1.05} C{1.05}<{\kern2pt}}
\toprule
& \multicolumn{3}{c}{\tstrut\bstrut\textbf{Uncond.\ Survival (\%)}} & \multicolumn{2}{c}{\textbf{Deficit $d_E$ (pp)}} \\
\cmidrule(lr){2-4} \cmidrule(l){5-6}
\tstrut\bstrut\textbf{Method} & \textbf{Conc.} & \textbf{Bal.} & \textbf{$\Delta$} & \textbf{$d_{\mathrm{conc}}$} & \textbf{$d_{\mathrm{bal}}$} \\
\midrule
\tstrut\textbf{Logit (raw)} & 32.6 & 95.7 & $+63.1$ & \normPill{5.7} & \normPill{5.7} \\
\rowcolor{bluerow}[2.3pt][2.3pt]\textbf{Logit (norm)} & 32.7 & 95.7 & $+63.0$ & \normPill{5.8} & \normPill{5.7} \\
\bstrut\textbf{Prob.\ mix.} & 87.1 & 95.0 & $+7.9$ & \textcolor{crose}{\textbf{60.2}} & \normPill{5.1} \\
\midrule
\rowcolor{sumrow}[2.3pt][2.3pt]\tstrut\bstrut\textbf{Merge $\theta_M$} & \textbf{26.9} & \textbf{90.0} & $\mathbf{+63.1}$ & \multicolumn{2}{c}{\textbf{5.1--5.7 at Bal.}} \\
\bottomrule
\end{tabularx}
\endgroup
\end{table}

Comparing merged survival $S_M$ with two-model output ensembling $S_E$ separates endpoint gains from weight-space deficits $d_E = S_E - S_M$:
\begin{align}
\Delta_M &= S_M^{\mathrm{bal}} - S_M^{\mathrm{conc}} \nonumber \\
&= \bigl(S_E^{\mathrm{bal}} - S_E^{\mathrm{conc}}\bigr) + \bigl(d_E^{\mathrm{conc}} - d_E^{\mathrm{bal}}\bigr). \label{eq:decomp}
\end{align}
Table~\ref{tab:ensemble-decomp} shows that while $\Delta_M = +63.1$ percentage points is invariant, its attribution depends on the ensemble predictor; see Appendix~\ref{app:allocation}. Under raw or standardized logit averaging, the ensemble carries the full $+63.0\text{--}63.1$-point gain while weight merging pays a steady $5.7\text{--}5.9$-point deficit across split arms ($13.1\text{--}14.1$ points on $2{,}383\text{--}3{,}133$ singly-stored facts). Under a probability mixture, $+55.1$ points come from shrinking a $60.2$-point concentrated deficit down to $5.1$ points. Across all three predictors, balanced pre-allocation brings single-checkpoint merging within $5.1\text{--}5.7$ percentage points of two-model output ensembling.

\section{Scaling and Real Merges}
\label{sec:scaling-real}

We next test whether exclusive-fact loss grows intrinsically with parameter count or tracks base pretraining depth, and whether open-weight merges show the same selective erosion, anchoring hierarchy, and update-norm regimes.

\begin{table}[t]
\caption{Zero-drift equal-weight exclusive-fact survival across MergeWorld parameter scales, base-model pretraining token budgets, and storage-gated doses $K$.}
\label{tab:scale-regimes}
\centering
\color{charcoal}
\small
\begingroup
\setlength{\tabcolsep}{2.8pt}
\setlength{\aboverulesep}{0pt}
\setlength{\belowrulesep}{0pt}
\renewcommand{\arraystretch}{1.07}
\begin{tabularx}{\columnwidth}{>{\kern2.5pt}l C{0.96} C{1.02} C{0.62} C{1.40}<{\kern2.5pt}}
\toprule
\tstrut\bstrut\textbf{Model} & \textbf{Base} & \textbf{Dose $K$} & \textbf{Runs} & \textbf{Excl.\ (\%)} \\
\midrule
\tstrut\textbf{30M} & \basePill{300M} & 64--128 & 9 & \textbf{29--47} \\
\rowcolor{bluerow}[3.0pt][3.0pt]\textbf{30M} & \basePill{300M} & 256--512 & 2 & \textbf{34--43} \\
\textbf{100M} & \basePill{300M} & 512 & 3 & \textbf{17--43} \\
\rowcolor{bluerow}[3.0pt][3.0pt]\bstrut\textbf{274M} & \basePill{300M} & 2{,}048 & 3 & \textcolor{crose}{\textbf{0.7--1.7}} \\
\midrule
\rowcolor{sumrow}[3.0pt][3.0pt]\tstrut\bstrut\textbf{274M ($4\times$)} & \hiPill{1.2B} & \textbf{128} & \textbf{3} & \textbf{33--53} \\
\bottomrule
\end{tabularx}
\endgroup
\end{table}

\subsection{Pretraining Scale Regimes}
\label{sec:scale-regimes}

Scaling MergeWorld from $30\mathrm{M}$ to $100\mathrm{M}$ and $274\mathrm{M}$ under a storage-gated dose ladder on the fixed $300\mathrm{M}$-token base at first seems to deepen post-merge loss in Table~\ref{tab:scale-regimes}. At $100\mathrm{M}$, equal-weight merging stays sub-$50\%$, and the frozen $t = 2.0$ $\Delta\mathrm{NLL}$ screen transfers unchanged at $82\text{--}96\%$ recall and $99\%$ precision. At $274\mathrm{M}$, passing the storage gate requires $K = 2{,}048$ and zero-drift survival collapses to $0.7\text{--}1.7\%$, matching pure dilution at $0.9\text{--}1.8\%$ on $\theta_0 + 0.5\delta_{\mathrm{own}}$.

Two counterfactual controls prove that this $274\mathrm{M}$ collapse reflects base undertraining as parameter count outgrows the fixed $300\mathrm{M}$-token base budget. Raising branch learning rates to $6 \times 10^{-4}$ or $10^{-3}$ on the $300\mathrm{M}$-token base fails to store facts at $K = 128$, keeping endpoint survival near the $1\%$ ghost floor. Retraining the $274\mathrm{M}$ base on $4\times$ tokens at $1.2\mathrm{B}$, by contrast, passes the gate at standard dose $K = 128$ with $97\text{--}99\%$ endpoint retention and restores merged survival to $33\text{--}53\%$ in Table~\ref{tab:scale-regimes}, just as $2\text{--}4\times$ exposure at $30\mathrm{M}$ holds retention steady across doses (Appendix~\ref{app:scaling-real}).

\begin{table*}[!t]
\caption{Branch-level audit across ten fine-tunes from five public $1.5\mathrm{B}\text{--}8\mathrm{B}$ equal-weight merges on PopQA, GSM8K, and MBPP. Cos.\ and Norm report float64 $\cos(\delta_A, \delta_B)$ and $\|\delta\|_F / \|\theta_0\|_F$, $G$ and $R$ split exclusive probes into base-unseen gains and base-anchored retentions, $S_{\mathrm{dis}}$ evaluates $\theta_0 + 0.5\delta_{\mathrm{own}}$, and $\Delta = S_{G+R} - S_{\mathrm{dis}}$ is cross-branch interference in percentage points.}
\label{tab:open-weight}
\centering
\color{charcoal}
\small
\begingroup
\setlength{\tabcolsep}{3.0pt}
\setlength{\aboverulesep}{0pt}
\setlength{\belowrulesep}{0pt}
\renewcommand{\arraystretch}{1.06}
\begin{tabularx}{\textwidth}{>{\kern3pt}l l C{0.78} C{0.92} C{0.84} C{0.86} C{1.00} C{0.94} C{1.12} C{1.54}<{\kern3pt}}
\toprule
\multicolumn{2}{c}{\tstrut\bstrut\textbf{Open-Weight Pair \& Branch}} & \multicolumn{2}{c}{\textbf{Geometry}} & \multicolumn{5}{c}{\textbf{Parent-Exclusive Probe Survival (\%)}} & \multicolumn{1}{c}{\textbf{Shared (\%)}} \\
\cmidrule(r){1-2} \cmidrule(lr){3-4} \cmidrule(lr){5-9} \cmidrule(l){10-10}
\tstrut\bstrut\textbf{Base Model} & \textbf{Fine-Tune Branch} & \textbf{Cos.} & \textbf{Norm} & \textbf{$G$} & \textbf{$R$} & \textbf{$G{+}R$} & \textbf{$S_{\mathrm{dis}}$} & \textbf{$\Delta$} & \textbf{Both $S$} \\
\midrule
\tstrut\textbf{Llama-3-8B} & Instruct ($n{=}175$) & 0.07 & \normPill{0.04} & 27.0 & 69.3 & \textbf{51.4} & 71.4 & $-20.0$ & \textbf{97.2} \\
\textbf{Llama-3-8B} & MAmmoTH2 ($n{=}353$) & 0.07 & \normPill{0.09} & 59.9 & 83.0 & \textbf{66.9} & 60.1 & $+6.8$ & \textbf{97.2} \\
\rowcolor{bluerow}[3.0pt][3.0pt]\textbf{Qwen3-8B-Base} & Qwen3-8B ($n{=}202$) & 0.19 & \normPill{0.08} & 44.1 & 67.9 & \textbf{59.9} & 72.8 & $-12.9$ & \textbf{98.2} \\
\rowcolor{bluerow}[3.0pt][3.0pt]\textbf{Qwen3-8B-Base} & R1-0528 ($n{=}69$) & 0.19 & \normPill{0.11} & 54.5 & 66.0 & \textbf{62.3} & 79.7 & $-17.4$ & \textbf{98.2} \\
\textbf{Mistral-7B-v0.1} & Instruct-v0.1 ($n{=}220$) & 0.03 & \normPill{0.04} & 48.4 & 90.4 & \textbf{72.3} & 81.8 & $-9.5$ & \textbf{98.3} \\
\bstrut\textbf{Mistral-7B-v0.1} & Zephyr-7B-$\beta$ ($n{=}38$) & 0.03 & \normPill{0.01} & 7.7 & 72.0 & \textbf{50.0} & 71.1 & $-21.1$ & \textbf{98.3} \\
\midrule
\rowcolor{bluerow}[3.0pt][3.0pt]\tstrut\textbf{Qwen2.5-7B} & Instruct ($n{=}247$) & 0.02 & \normPill{0.01} & 10.7 & 30.6 & \textcolor{crose}{\textbf{28.3}} & 92.3 & \textcolor{crose}{\textbf{$-64.0$}} & \textbf{84.2} \\
\rowcolor{bluerow}[3.0pt][3.0pt]\bstrut\textbf{Qwen2.5-7B} & Math-7B ($n{=}133$) & 0.02 & \normPill{1.01} & 46.9 & 67.6 & \textbf{52.6} & 54.9 & $-2.3$ & \textbf{84.2} \\
\midrule
\tstrut\textbf{Qwen2.5-1.5B} & Coder-1.5B ($n{=}295$) & \textbf{0.41} & \normPill{0.63} & 11.8 & 17.8 & \textcolor{crose}{\textbf{16.3}} & 32.9 & $-16.6$ & \textcolor{crose}{\textbf{60.8}} \\
\bstrut\textbf{Qwen2.5-1.5B} & Math-1.5B ($n{=}110$) & \textbf{0.41} & \normPill{1.08} & 26.3 & 43.4 & \textcolor{crose}{\textbf{34.5}} & 26.4 & $+8.1$ & \textcolor{crose}{\textbf{60.8}} \\
\midrule
\rowcolor{sumrow}[3.0pt][3.0pt]\tstrut\bstrut\textbf{Pooled Summary} & \textbf{10 branches ($1{,}842$)} & \textcolor{charcoal!50}{--} & \textcolor{charcoal!50}{--} & \multicolumn{2}{c}{\textbf{$G < R < S$ (10/10)}} & \textbf{48.5} & \textbf{63.7} & $\mathbf{-15.2}$ & \textbf{91.4} \\
\bottomrule
\end{tabularx}
\endgroup
\end{table*}

\subsection{Five Open-Weight Merges}
\label{sec:open-weight}

Injecting $2{,}000$ disjoint exclusive facts per branch plus $1{,}000$ shared facts into OLMo-2-1B ($9\%$ ghost floor) first confirms selectivity by construction at $1\mathrm{B}$: merging retains $78\text{--}79\%$ of shared vs.\ $30\text{--}35\%$ of exclusive facts, replicated on five folded-attribute seeds (Appendix~\ref{app:allocation}). Auditing all ten branches of five public $1.5\mathrm{B}\text{--}8\mathrm{B}$ same-base merges on PopQA~\citep{mallen2023popqa}, GSM8K~\citep{cobbe2021gsm8k}, and MBPP~\citep{austin2021mbpp} in Table~\ref{tab:open-weight} (observational provenance by parent ability, testing selective loss without claiming an allocation intervention) shows the same gap. Across three light fine-tune pairs, dual-parent items survive at $97.2\text{--}98.3\%$ vs.\ $50.0\text{--}72.3\%$ on exclusive items, persisting within margin terciles ($55\text{--}100\%$ vs.\ $15\text{--}83\%$) and greedy open generation ($94\text{--}96\%$ vs.\ $44\text{--}77\%$). Splitting exclusive items into base-unseen gains $G$ and base-anchored retentions $R$ obeys $G < R < S$ in all $10/10$ branches. On Llama-3-8B, overall candidate-strip accuracy beats both parents ($0.355$ vs.\ $0.282, 0.340$) while open-generation accuracy sits between them ($0.529$ vs.\ $0.581, 0.321$), masking loss unless exclusive slices are tracked.

Weight geometry in Table~\ref{tab:open-weight} further shows that update magnitude tracks severe failure where task-vector angle does not. Merging Qwen2.5-1.5B Coder and Math has the highest cosine ($0.41$) yet largest norms ($0.63, 1.08$) and collapses hardest. In asymmetric Qwen2.5-7B Instruct and Math, the heavy Math update inflicts $-64.0$ points of interference on Instruct, and foreign updates lower survival in $8/10$ branches overall ($63.7\%$ to $48.5\%$). Frozen $t = 2.0$ $\Delta\mathrm{NLL}$ catches deep Qwen2.5-1.5B collapse ($89\%$ recall, $90\%$ precision) while dropping to $7\text{--}22\%$ recall ($0.53\text{--}0.73$ AUC) on shallow light fine-tunes, motivating Section~\ref{sec:calibration}'s calibration.

\section{Measurement Calibration}
\label{sec:calibration}

Sections~\ref{sec:baselines} and~\ref{sec:open-weight} noted that comparing raw margin residuals across checkpoints risks conflating knowledge damage with benign logit-temperature shifts. For ordinal ranking audits, multiplying a model's logits by $z \mapsto c z$ ($c > 0$) preserves every candidate ranking, yet flips any unnormalized additive residual $D_{\mathrm{add}}(f) = m_1(f) - m_2(f)$ of degree-1 margins once $c_2$ crosses $m_1(f)/m_2(f)$. Dividing each margin by a non-vanishing positive-homogeneous degree-1 scale statistic $s(\theta)$ restores exact algebraic invariance:
\begin{equation}
D_{\mathrm{mul}}(f) = \frac{m_{\mathrm{meas}}(f)}{s(\theta_M)} - \frac{m_{\mathrm{dis}}(f)}{s(\theta_{\mathrm{dis}})}. \label{eq:dmul}
\end{equation}
We set $s(\theta) = |\gamma_\theta|$ via the ghost-pool median margin $\gamma_\theta$ in MergeWorld, and use full-vocabulary logit standard deviation across the fixed probe battery on public checkpoints, reproducing deep-drift interference signs across all $9/9$ deep-drift cells in every campaign.

\begin{figure*}[t]
\centering
\includegraphics[width=\textwidth]{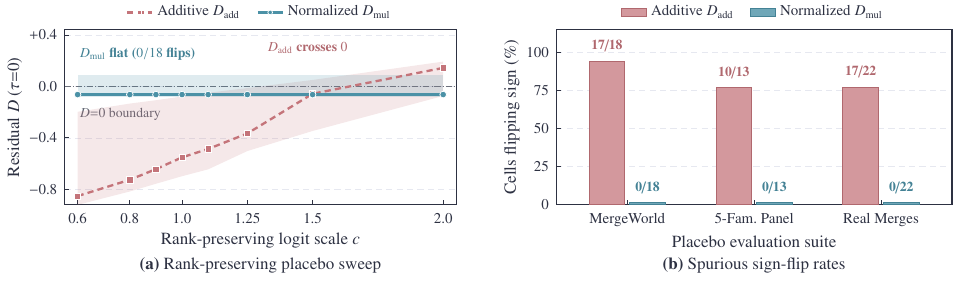}
\caption{Rank-preserving logit rescaling flips unnormalized additive residuals across synthetic and real merges, whereas scale-normalized $D_{\mathrm{mul}}$ stays invariant. \textbf{(a)} Median and IQR trajectories of $D_{\mathrm{add}}$ versus $D_{\mathrm{mul}}$ across $18$ MergeWorld units at $\tau = 0$ over $z_{\mathrm{ref}} \mapsto c z_{\mathrm{ref}}$ ($c \in [0.6, 2.0]$). \textbf{(b)} Powered cells flipping sign across the wide MergeWorld scan ($c \in [0.5, 2.5]$; $12/18$ within $[0.6, 2.0]$) and two public open-weight evaluation suites ($c \in [0.6, 2.0]$).}
\label{fig:calibration}
\end{figure*}

\subsection{Placebo and Power Audits}
\label{sec:placebo-power}

In Figure~\ref{fig:calibration}, rescaling $z_{\mathrm{ref}} \mapsto c z_{\mathrm{ref}}$ flips $D_{\mathrm{add}}$ in $17/18$ MergeWorld units over $c \in [0.5, 2.5]$ ($c^* \in [1.20, 2.41]$; $12/18$ on $[0.6, 2.0]$). On public weights, where measured logit-scale ratios span $0.56\text{--}1.11$, rescaling over $c \in [0.6, 2.0]$ flips $D_{\mathrm{add}}$ on documented OLMo-2-1B at $c^* = 1.11$, in $10/13$ powered five-family cells, and in $17/22$ open-weight merge cells. Normalized $D_{\mathrm{mul}}$ flips in $0/18$ synthetic and $0/22$ open-weight cells while staying non-negative in $8/18$ zero-drift units so it never rubber-stamps degradation. Two scope boundaries apply: in our $24$-paper census ($2020\text{--}2026$, Appendix~\ref{app:calibration}), $17/24$ studies use residual signs and $17/24$ leave scale undeclared ($13/24$ both), while $0/24$ sign-read Equation~\ref{eq:dmul}'s degree-1 margin; and on a $10{,}427$-fact two-mechanism deliberate-forgetting test, $D_{\mathrm{mul}}$ records $0.77$ pooled recall below our $0.80$ gate, catching $97.7\text{--}100\%$ of deep forgetting at $\le 0.17\%$ false alarms while missing shallow margin shifts.

\subsection{Audit Operating Rules}
\label{sec:operating-rules}

Together, our empirical and calibration findings yield four operating rules for language model merging: (1) evaluate per-parent exclusive slices directly with rank or ghost-calibrated indicators because flat loss barriers and strong aggregate scores hide exclusive forgetting; (2) pair merged retention with pure dilution $\theta_0 + \alpha\delta_{\mathrm{own}}$ before attributing sub-$50\%$ retention to cross-branch interference; (3) normalize cross-checkpoint margin residuals via Equation~\ref{eq:dmul} or run a temperature-rescaling placebo; and (4) split per-fact exposures across branches prior to merging when data routing is controllable, or run canary-calibrated $\Delta\mathrm{NLL}$ screening against storing parents on fixed checkpoints.

\section{Related Work, Limitations, and Conclusion}
\label{sec:related-conclusion}

\subsection{Related Work}
\label{sec:related}

\paragraph{Mode Connectivity and Merge Operators.}
Interpolation studies measured loss or error barriers between shared-trajectory runs \citep{frankle2020lmc} and tested how permutation symmetries affect barrier height across independent networks \citep{entezari2022permutation,ainsworth2023gitrebasin}, while averaging fine-tuned checkpoints improved aggregate accuracy and robustness \citep{wortsman2022soups}. Subsequent fusion methods combined task vectors with optional scaling \citep{ilharco2023taskarith}, trimmed updates and aggregated sign-aligned entries \citep{yadav2023ties}, randomly dropped and rescaled homologous deltas before merging \citep{yu2023dare}, learned taskwise or layerwise coefficients on unlabeled test data \citep{yang2024adamerging}, and applied task-specific masks with rescalers \citep{huang2024emr}. Evaluating aggregate task benchmarks without tracking by-construction per-fact provenance leaves open whether low midpoint loss barriers protect singly-stored facts or fixed-density sparsification rescues concentrated branch-exclusive knowledge.

\paragraph{Factual Storage and Fusion Forgetting.}
Prior analyses localized GPT factual recall computations via causal tracing \citep{meng2022rome}, distinguished knowledge memorization from question-answering extraction in synthetic biographies \citep{allenzhu2023physics}, and showed that client partitioning alters canary recovery under federated averaging \citep{thakkar2021understanding}. Recent fusion studies found stronger retention of shared training examples or visual cues than unshared ones \citep{zaman2024fuse,hess2025forgetting} and observed merged memory models trailing joint retraining on NarrativeQA \citep{quek2026memo}, alongside methodological checks on saliency randomization \citep{adebayo2018sanity}, control probes \citep{hewitt2019control}, and apparent emergence across alternative metrics \citep{schaeffer2023mirage}. Our work complements these lines by jointly controlling fact provenance, exposure allocation, and post-exposure drift while calibrating cross-checkpoint residuals against logit rescaling, showing that fixed-budget pre-merge exposure splitting rescues exclusive retention where fixed-density post-hoc sparsification falls short.

\subsection{Limitations}
\label{sec:limitations}

\paragraph{Synthetic Versus Observational Provenance.}
MergeWorld and our controlled OLMo-2-1B experiments establish exact causal provenance on template-structured entity-attribute triples isolating factual storage from multi-step reasoning chains. Conversely, our five $1.5\mathrm{B}\text{--}8\mathrm{B}$ public open-weight merges define exclusive and shared cohorts observationally by parent answer ability across PopQA, GSM8K, and MBPP, where GSM8K and MBPP candidate-strip probes score final-answer slot ranking alongside our candidate-free greedy open-generation checks. Since public fine-tune training corpora are fixed and unobserved, those five open-weight pairs validate selective exclusive erosion, base-anchoring hierarchies, and update-norm regimes without testing an Allocation Law training intervention.

\paragraph{Allocation and Operator Scope.}
Our direct fixed-budget allocation interventions evaluate equal-weight linear averaging at $\alpha = 0.5$ and zero post-exposure drift $\tau = 0$ at $30\mathrm{M}$ and $1\mathrm{B}$ parameter scales. Extending pre-merge exposure splitting across deep post-exposure drift schedules, asymmetric branch mixing weights, or decentralized multi-node continual pretraining above $7\mathrm{B}$ parameters remains open. In addition, our post-hoc operator baseline evaluates TIES merging at a fixed density of $0.5$ on the identical allocation checkpoints without sweeping pruning densities or learned per-layer routing, so our results bound fixed-setting sparsification at this operating point without ruling out tuning-assisted fusion methods.

\paragraph{Diagnostic Calibration and Power.}
Both post-hoc diagnostic tools carry explicit operational constraints. Per-fact $\Delta\mathrm{NLL}$ screening requires storing-parent checkpoints, candidate probes, and domain canary facts to calibrate its cardinal threshold $t$. While reliable on deep collapse, it loses sensitivity under disjoint held-out paraphrases and on shallow-loss light fine-tunes, where fixed-threshold recall drops to $7\text{--}22\%$. Likewise, per-model scale normalization in $D_{\mathrm{mul}}$ eliminates temperature-rescaling sign flips algebraically and detects deep forgetting reliably, yet records $0.77$ pooled recall below our pre-registered $0.80$ gate from lower sensitivity on mild margin shifts. Both instruments therefore serve as high-specificity detectors of substantial exclusive loss, and auditing subtle item drift on light fine-tunes requires denser multi-template probes.

\subsection{Conclusion}
\label{sec:conclusion}

Weight averaging of language models acts as a consensus filter that reliably preserves shared capabilities while silently eroding branch-exclusive knowledge behind flat loss barriers and strong aggregate scores. By disentangling immediate weight dilution from drift-induced cross-branch interference across controlled MergeWorld runs, billion-parameter OLMo-2-1B interventions, and five open-weight merges, we show that post-hoc rescaling and fixed-setting sparsification cannot replace dual-branch storage. When multi-branch training data routing is controllable, the Allocation Law offers a zero-extra-budget remedy by splitting per-fact exposures across branches before merging. When merging fixed third-party checkpoints, canary-calibrated per-fact $\Delta\mathrm{NLL}$ screening and scale-normalized margin residuals equip practitioners to audit what consensus averaging drops.

\section*{Impact Statement}
This paper presents work whose goal is to advance the field of Machine Learning by clarifying when weight-averaging model merges preserve or silently drop branch-specific factual knowledge. All experiments use deterministically generated synthetic entity-attribute triples and publicly released open-weight language model checkpoints evaluated on public academic benchmarks, with no human subjects, personally identifiable information, or proprietary user data. Because aggregate benchmark gains can conceal localized loss of specialized domain facts after model fusion, our pre-merge allocation rule, canary-calibrated $\Delta\mathrm{NLL}$ screen, and scale-normalized residual diagnostics aim to strengthen pre-deployment auditing for merged language models.

\clearpage
\setcounter{dbltopnumber}{2}
\appendix
\section{Experimental Protocols and Readout Robustness}
\label{app:protocols}

\begin{table*}[!t]
\caption{Measurement conventions by experimental arm. Conditional drift audits isolate merge erosion on facts learned before merging, whereas fixed-budget allocation experiments score all assigned facts unconditionally so exposure splitting cannot shift denominators.}
\label{tab:app-conventions}
\centering
\color{charcoal}
\small
\begingroup
\setlength{\tabcolsep}{4pt}
\setlength{\aboverulesep}{0pt}
\setlength{\belowrulesep}{0pt}
\renewcommand{\arraystretch}{1.10}
\begin{tabularx}{\textwidth}{>{\kern3pt}l >{\raggedright\arraybackslash}X >{\raggedright\arraybackslash}X l<{\kern3pt}}
\toprule
\tstrut\bstrut\textbf{Experimental Arm} & \textbf{Cohort \& Denominator} & \textbf{Survival Criterion} & \textbf{Chance / Scale Floor} \\
\midrule
\tstrut\textbf{MergeWorld drift \& scale} & Endpoint-surviving exclusive facts $F_{\mathrm{live}}$ & Template-mean margin $\ge q_{99}(\theta)$ & Per-model ghost $q_{99}$ ($1\%$) \\
\rowcolor{bluerow}[3.5pt][3.5pt]\textbf{MergeWorld allocation} & All $2{,}000$ assigned facts per split arm & Template-mean margin $\ge q_{99}(\theta)$ & Per-model ghost $q_{99}$ ($1\%$) \\
\textbf{OLMo-2-1B allocation} & All $800$ mirror-pooled facts per arm & Candidate-strip top-1 \& greedy open gen. & Ghost pool ($8\text{--}10\%$) \\
\rowcolor{bluerow}[3.5pt][3.5pt]\bstrut\textbf{Five $1.5\mathrm{B}\text{--}8\mathrm{B}$ merges} & Parent-exclusive $G{+}R$ ability cohort & Candidate-strip top-1 \& greedy open gen. & Base / sibling ability strata \\
\bottomrule
\end{tabularx}
\endgroup
\end{table*}

\paragraph{Universe Construction and Prompt Templates.}
Table~\ref{tab:app-conventions} summarizes provenance definitions, evaluation denominators, and chance floors across experimental arms. MergeWorld generates synthetic facts deterministically under fixed generator seed $20260814$ over an $8{,}192$-token vocabulary partitioned into dedicated $128$-value segments across eight attributes ($1{,}024$ total candidate value tokens), with each target $v_i$ as a single sentence-final token. Each universe instantiates $6{,}000$ shared facts, two disjoint twin-balanced $6{,}000$-fact exclusive pools for Branches A and B, a $6{,}000$-fact allocation pool for Section~\ref{sec:allocation}, $2{,}000$ never-rendered ghost facts, and $200{,}000$ filler entities. Decompressed fact streams across campaigns are verified byte-identical. Each attribute pairs eight training paraphrase templates (measuring storage retention) with three disjoint held-out templates (measuring phrasing transfer).

\paragraph{Model Architectures and Training Schedules.}
Our primary $29.6\mathrm{M}$-parameter decoder Transformer uses $8$ layers, hidden dimension $512$, feed-forward dimension $2{,}048$, context length $512$, tied input-output embeddings, and bfloat16 AdamW optimization. A shared base checkpoint $\theta_0$ trains for $300\mathrm{M}$ tokens on filler text and shared facts; at $\tau = 0$, the equal-weight midpoint filler loss sits $13.6\%$ below the endpoint mean (relative barrier $-0.1357$). Branches A and B fork from $\theta_0$ with full AdamW moments and learn their $6{,}000$ exclusive facts mixed $1{:}1$ with filler at constant post-warmup learning rate $3 \times 10^{-4}$, followed by pure-filler drift across nested checkpoints $\tau \in \{0,\allowbreak 3.1\mathrm{M},\allowbreak 6.3\mathrm{M},\allowbreak 12.5\mathrm{M},\allowbreak 25\mathrm{M},\allowbreak 50\mathrm{M},\allowbreak 100\mathrm{M},\allowbreak 200\mathrm{M}\}$ tokens. Nine independent runs span Campaign 1 ($K = 128$, $25\mathrm{M}$ exposure tokens, seeds $\{42, 1042, 2042\}$), its three-seed extension Campaign 1x ($K = 128$, seeds $\{6784, 403, 1189\}$, endpoint rank-1 storage health $94.8\text{--}96.6\%$), and half-dose Campaign 2 ($K = 64$, $12.5\mathrm{M}$ exposure tokens above the $0.90$ rank-1 storage gate, seeds $\{3184, 5383, 7192\}$). Scale-ladder runs in Section~\ref{sec:scale-regimes} expand to $100\mathrm{M}$ and $274\mathrm{M}$ parameters over seeds $\{42, 1042, 2042\}$, and $1\mathrm{B}$ runs in Section~\ref{sec:1b-validation} continue training OLMo-2-0425-1B \citep{olmo2025}.

\begin{table}[!t]
\caption{Zero-drift equal-weight exclusive survival across six readout criteria on Campaign 1 ($K = 128$, six seed-by-branch units on $F_{\mathrm{live}}$). Severe post-merge erosion holds across every threshold and rank readout convention.}
\label{tab:app-readouts}
\centering
\color{charcoal}
\small
\begingroup
\setlength{\tabcolsep}{2.2pt}
\setlength{\aboverulesep}{0pt}
\setlength{\belowrulesep}{0pt}
\renewcommand{\arraystretch}{1.08}
\begin{tabularx}{\columnwidth}{>{\kern2.5pt}l C{0.90} C{1.10}<{\kern2.5pt}}
\toprule
\tstrut\bstrut\textbf{Readout Criterion} & \textbf{Merged (\%)} & \textbf{Endpoint (\%)} \\
\midrule
\tstrut Ghost-$q_{98}$ margin & 46.1--55.6 & \textcolor{charcoal!50}{--} \\
\rowcolor{bluerow}[2.5pt][2.5pt]\textbf{Ghost-$q_{99}$ (primary $S$)} & \textbf{37.4--41.9} & \textbf{100.0} \\
Ghost-$q_{99.5}$ margin & 23.5--33.7 & \textcolor{charcoal!50}{--} \\
\rowcolor{bluerow}[2.5pt][2.5pt]Template-mean rank $\le 1.5$ & 26.9--32.6 & \textcolor{charcoal!50}{--} \\
Strict rank-1 (all templates) & 14.8--19.2 & 82.2--90.1 \\
\rowcolor{bluerow}[2.5pt][2.5pt]\bstrut Held-out templates ($q_{99}$) & 1.6--6.0 & 2.5--14.8 \\
\bottomrule
\end{tabularx}
\endgroup
\end{table}

\begin{table}[t]
\caption{Nine-run cross-readout consensus across drift $\tau$: count of runs (out of $9$) where \emph{both} branches score worse at $\theta_M$ than pure dilution $\theta_0 + 0.5\delta_{\mathrm{own}}$. Rank, log-odds, and $D_{\mathrm{mul}}$ split at $\tau = 0$ ($5/9$) and converge to $9/9$ at $\tau \ge 50\mathrm{M}$.}
\label{tab:app-consensus}
\centering
\color{charcoal}
\small
\begingroup
\setlength{\tabcolsep}{2.0pt}
\setlength{\aboverulesep}{0pt}
\setlength{\belowrulesep}{0pt}
\renewcommand{\arraystretch}{1.08}
\begin{tabularx}{\columnwidth}{>{\kern2pt}l C{0.62} C{1.00} C{1.08} C{0.96} C{1.34}<{\kern2pt}}
\toprule
\tstrut\bstrut\textbf{Readout vs.\ $\theta_{\mathrm{dis}}$} & \textbf{$0$} & \textbf{$6.3\mathrm{M}$} & \textbf{$12.5\mathrm{M}$} & \textbf{$25\mathrm{M}$} & \textbf{${\ge}50\mathrm{M}$} \\
\midrule
\tstrut Raw margin $m_{\mathrm{top1}}$ & 9 & 9 & 9 & 9 & 9 \\
\rowcolor{bluerow}[2.2pt][2.2pt]Strict rank-1 & 5 & 5 & 6 & 8 & \textbf{9} \\
Median rank $\bar{r}$ & 5 & 5 & 7 & 8 & \textbf{8--9} \\
\rowcolor{bluerow}[2.2pt][2.2pt]Target $\mathrm{logp}$ & 5 & 5 & 5 & 6 & \textbf{9} \\
Log-odds $m_{\mathrm{nll}}$ & 5 & 5 & 5 & 6 & \textbf{9} \\
\rowcolor{bluerow}[2.2pt][2.2pt]\bstrut\textbf{Normalized $D_{\mathrm{mul}}$} & \textbf{5} & \textbf{6} & \textbf{7} & \textbf{8} & \textbf{9} \\
\bottomrule
\end{tabularx}
\endgroup
\end{table}

\begin{table*}[!t]
\caption{Per-seed branch-pooled exclusive survival trajectories $S(\tau, w_{\mathrm{own}})$ (\%) across all eight post-exposure drift tiers $\tau$ for Campaign 1 ($K = 128$) and Campaign 2 ($K = 64$), with six-seed ranges at asymmetric weights $w_{\mathrm{own}} \in \{0.25, 0.75\}$ and per-branch active cohort sizes $n_{\mathrm{live}}$. Including Campaign 1x (seeds $\{6784, 403, 1189\}$, $\tau = 0$ survival up to $47.2\%$), equal-weight survival remains strictly below $50\%$ across all $72/72$ run-by-drift pairs and $144/144$ branch cells.}
\label{tab:app-trajectories}
\centering
\color{charcoal}
\small
\begingroup
\setlength{\tabcolsep}{2.6pt}
\setlength{\aboverulesep}{0pt}
\setlength{\belowrulesep}{0pt}
\renewcommand{\arraystretch}{1.08}
\begin{tabularx}{\textwidth}{>{\kern3pt}l C{0.93} C{0.93} C{0.93} C{0.93} C{0.93} C{0.93} C{1.02} C{1.10} C{1.30}<{\kern3pt}}
\toprule
& \multicolumn{3}{c}{\tstrut\bstrut\textbf{Campaign 1 ($K{=}128$, $0.5$)}} & \multicolumn{3}{c}{\textbf{Campaign 2 ($K{=}64$, $0.5$)}} & \multicolumn{2}{c}{\textbf{Asym.\ $w_{\mathrm{own}}$ (\%)}} & \multicolumn{1}{c}{\textbf{Active Cohort}} \\
\cmidrule(lr){2-4} \cmidrule(lr){5-7} \cmidrule(lr){8-9} \cmidrule(l){10-10}
\tstrut\bstrut\textbf{Drift $\tau$} & \textbf{s42} & \textbf{s1042} & \textbf{s2042} & \textbf{s3184} & \textbf{s5383} & \textbf{s7192} & \textbf{$w{=}0.25$} & \textbf{$w{=}0.75$} & \textbf{$n_{\mathrm{live}}$} \\
\midrule
\tstrut $0$ & 41.7 & 39.3 & 37.7 & 41.8 & 39.6 & 29.9 & 3.9--7.1 & 78.2--92.7 & $5{,}631\text{--}5{,}892$ \\
\rowcolor{bluerow}[2.6pt][2.6pt]$3.1\mathrm{M}$ & 37.9 & 28.3 & 36.2 & 24.9 & 35.0 & 21.8 & 3.6--7.1 & 66.7--87.4 & $4{,}969\text{--}5{,}732$ \\
$6.3\mathrm{M}$ & 31.0 & 33.8 & 32.0 & 24.0 & 27.8 & 20.1 & 4.0--5.9 & 62.0--87.0 & $4{,}071\text{--}5{,}387$ \\
\rowcolor{bluerow}[2.6pt][2.6pt]$12.5\mathrm{M}$ & 25.2 & 32.8 & 27.8 & 21.9 & 29.0 & 19.6 & 3.6--6.3 & 56.9--81.6 & $2{,}602\text{--}4{,}773$ \\
$25\mathrm{M}$ & 19.9 & 24.0 & 27.6 & 22.2 & 23.8 & 23.1 & 3.1--7.5 & 57.7--77.6 & $1{,}668\text{--}3{,}469$ \\
\rowcolor{bluerow}[2.6pt][2.6pt]$50\mathrm{M}$ & 21.9 & 20.0 & 27.0 & 24.9 & 20.6 & 22.7 & 3.7--9.7 & 57.8--73.1 & $886\text{--}2{,}492$ \\
$100\mathrm{M}$ & 23.5 & 26.2 & 23.4 & 29.5 & 18.5 & 31.3 & 4.1--13.7 & 54.7--72.8 & $499\text{--}1{,}878$ \\
\rowcolor{bluerow}[2.6pt][2.6pt]\bstrut $200\mathrm{M}$ & 28.8 & 18.4 & 23.6 & 34.2 & 21.8 & 33.2 & 4.7--20.4 & 52.1--67.3 & $248\text{--}1{,}356$ \\
\midrule
\rowcolor{sumrow}[2.6pt][2.6pt]\tstrut\bstrut\textbf{Max over $\tau$} & \textbf{41.7} & \textbf{39.3} & \textbf{37.7} & \textbf{41.8} & \textbf{39.6} & \textbf{33.2} & \textbf{3.1--20.4} & \textbf{52.1--92.7} & \textbf{All ${<}50\%$} \\
\bottomrule
\end{tabularx}
\endgroup
\end{table*}

\paragraph{Readout Criteria, Log-Odds Consensus, and Nine-Run Trajectories.}
Table~\ref{tab:app-readouts} confirms that substantial zero-drift exclusive erosion holds across threshold and rank definitions, staying strictly below $50\%$ under our primary $q_{99}$ criterion ($37.4\text{--}41.9\%$) and all stricter rank or quantile rules ($14.8\text{--}33.7\%$), while even the looser $q_{98}$ threshold retains only $46.1\text{--}55.6\%$. Table~\ref{tab:app-consensus} compares raw top-1 margins against rank, target log-probability, target $\mathrm{NLL}$ log-odds ($m_{\mathrm{nll}}$), and ghost-normalized $D_{\mathrm{mul}}$ across all nine runs: while raw unnormalized margins claim $9/9$ interference at $\tau = 0$ due to reference-scale inflation on seeds with value-segment scale ratios $\ge 1.46$, all five scale-free or normalized readouts split $5/9$ at $\tau = 0$ and converge to unanimous $9/9$ interference at deep drift ($\tau \ge 50\mathrm{M}$, with median rank reaching $8/9$ at $50\mathrm{M}\text{--}100\mathrm{M}$ and $9/9$ at $200\mathrm{M}$). Table~\ref{tab:app-trajectories} reports the complete per-seed survival trajectories across $\tau \in [0, 200\mathrm{M}]$. Because $F_{\mathrm{live}}$ shrinks with endpoint drift, tracking the fixed $\tau = 0$ survivor cohort across all $\tau$ tiers independently reproduces both-branch interference in $3/3$ runs of every campaign from $\tau \ge 50\mathrm{M}$. Furthermore, post-merge annealing on $5\mathrm{M}$ pure-filler tokens at learning rate $3 \times 10^{-5}$ revives at most $\rho_{\mathrm{repair}} \le 1.44\%$ of merge-lost facts across all $24$ Campaign 1 cells (pooled $0.28\text{--}0.77\%$).

\paragraph{Out-of-Universe, Dose-Matched, and Filler-Only-Base Controls.}
To rule out single-generator artifacts and base-pretraining confounds in Universe 1 (where base-stage shared facts decayed to $0.2\text{--}0.8\%$ rank-1 during exclusive blocks), Universe 2 regenerates fresh entities, values, and templates while placing shared facts into both branches' exposure blocks with drift maintenance across six runs. On gate-passing seeds $\{913,\allowbreak 733,\allowbreak 919\}$ ($94\text{--}96\%$ endpoint health), dual-stored shared facts survive merging at $96\text{--}99\%$ versus $30\text{--}43\%$ on exclusive facts. A four-seed dose-matched control halves per-branch shared exposure to $K = 64$ (matching total dose $128$ of exclusive facts), retaining $82\text{--}97\%$ shared versus $23\text{--}40\%$ exclusive on gate-passing seeds ($89\text{--}97\%$ versus $32\text{--}37\%$ on a third fresh generator seed). Finally, a three-seed clean-control arm trains $\theta_0$ exclusively on filler so shared facts never appear before forking, still retaining $87\text{--}89\%$ of dual-stored facts versus $19\text{--}31\%$ on singly-stored exclusive facts.

\section{Counterfactual Mechanism Controls and Per-Fact \texorpdfstring{$\Delta\mathrm{NLL}$}{Delta-NLL} Screening}
\label{app:screening}

\begin{table}[!t]
\caption{Per-fact $\Delta\mathrm{NLL}$ screening sweep (in nats) across Campaign 1 / Campaign 2 / Campaign 1x ($481{,}879$ cohort evaluations and $339{,}400$ lost-fact events). Unthresholded sign checks at $t = 0$ trigger false alarms on $93\text{--}94\%$ of survivors, whereas $t = 2.0$ nats balances recall and specificity.}
\label{tab:app-dnll}
\centering
\color{charcoal}
\small
\begingroup
\setlength{\tabcolsep}{2.2pt}
\setlength{\aboverulesep}{0pt}
\setlength{\belowrulesep}{0pt}
\renewcommand{\arraystretch}{1.08}
\begin{tabularx}{\columnwidth}{>{\kern2pt}l C{0.97} C{0.97} C{1.06}<{\kern2pt}}
\toprule
\tstrut\bstrut\textbf{$t$ (nats)} & \textbf{Recall} & \textbf{Precision} & \textbf{False Alarm} \\
\midrule
\tstrut $> 0.0$ & 1.00/1.00/1.00 & 0.70/0.73/0.72 & \textcolor{crose}{\textbf{0.93/0.93/0.94}} \\
\rowcolor{bluerow}[2.2pt][2.2pt]$> 1.0$ & 0.97/0.96/0.98 & 0.79/0.84/0.84 & 0.56/0.47/0.46 \\
$> 1.5$ & 0.92/0.86/0.93 & 0.86/0.92/0.91 & 0.32/0.20/0.23 \\
\rowcolor{sumrow}[2.2pt][2.2pt]\textbf{$> 2.0$} & \textbf{0.79/0.70/0.81} & \textbf{0.94/0.98/0.96} & \textbf{0.12/0.04/0.08} \\
$> 2.5$ & 0.62/0.54/0.66 & 0.99/1.00/0.99 & 0.02/0.00/0.02 \\
\rowcolor{bluerow}[2.2pt][2.2pt]\bstrut $> 3.0$ & 0.44/0.41/0.50 & 1.00/1.00/1.00 & 0.00/0.00/0.00 \\
\bottomrule
\end{tabularx}
\endgroup
\end{table}

\paragraph{Dilution, Foreign-Fact Interference, and Post-Hoc Operators.}
Three counterfactual evaluations on frozen Campaign 1 checkpoints ($\tau \in \{0, 50\mathrm{M}\}$, seeds $\{42, 1042, 2042\}$) separate weight dilution from active cross-branch conflict. First, in the filler-only twin control, twin branch $B'$ forks from the same $\theta_0$ and optimizer state, replaces foreign-fact slots with matched-token filler throughout exposure, and drifts for $50\mathrm{M}$ tokens: foreign-fact learning $S(\theta_A, \theta_B) - S(\theta_A, \theta_{B'})$ reduces retention in $6/6$ seed-by-drift cells ($-0.8$ to $-9.5$ percentage points), whereas generic filler drift $S(\theta_A, \theta_{B'}) - S_{\mathrm{dis}}$ has unstable sign ($-18.4$ to $+18.7$ percentage points). Second, task-arithmetic scaling $\theta_0 + \lambda(\delta_A + \delta_B)$ over $\lambda \in \{0.25, 0.50, 0.75, 1.00, 1.25\}$ peaks at $26\text{--}55\%$ survival near $\lambda \in [0.50, 0.75]$ before collapsing to $1\text{--}28\%$ for $\lambda \ge 1.00$, while keeping Branch A unscaled via $\theta_A + 0.5\delta_B$ drops survival from $49\text{--}87\%$ at $\tau = 0$ to $16\text{--}41\%$ at $\tau = 50\mathrm{M}$. Third, evaluating TIES (density $0.5$) and DARE (drop rate $p = 0.5$) across all nine runs at each operator's ghost-$q_{99}$ threshold yields comparable $\tau = 0$ exclusive retention ($25\text{--}44\%$, TIES marginally highest), but diverges for $\tau \ge 50\mathrm{M}$, where linear averaging retains $22\text{--}32\%$ (medians) ahead of TIES ($12\text{--}21\%$) and DARE ($7\text{--}16\%$).

\paragraph{Prevalence Sensitivity and Independent Damage Validation.}
Table~\ref{tab:app-dnll} details the three-campaign threshold sweep behind Figure~\ref{fig:silent-loss}c. Across any convex mixture $L_{\mathrm{mix}}(\alpha; p) = p L_{\mathrm{fact}} + (1 - p) L_{\mathrm{filler}}$ ($p \in [0, 1]$), the $24$-cell Campaign 1 midpoint barrier median remains $\le -0.040$, and screening against the two-parent endpoint mean recalls only $39.7\%$ of lost facts. Against the storing parent $\theta_{\mathrm{own}}$, lost-fact $\Delta\mathrm{NLL}$ medians reach $2.82 / 2.64 / 3.00$ nats versus $1.12 / 0.95 / 0.92$ nats on survivors. Five robustness checks qualify the frozen $t = 2.0$ screen: (a) per-run macro recall spans $46\text{--}85\%$ (median $81\%$) at $89\text{--}100\%$ precision across the nine runs; (b) holding recall and false-alarm rates fixed, Bayes precision shifts from $94\text{--}98\%$ at MergeWorld's $70\%$ loss prevalence to $42\text{--}66\%$, $27\text{--}48\%$, and $6\text{--}15\%$ at $10\%$, $5\%$, and $1\%$ loss prevalences; (c) scoring survival on held-out paraphrase templates while computing $\Delta\mathrm{NLL}$ on training templates lowers recall to $44\text{--}60\%$ ($72\text{--}76\%$ precision); (d) thresholding $\theta_M$'s raw target NLL alone reaches $68\text{--}71\%$ recall at $97\text{--}98\%$ precision, showing that $\theta_{\mathrm{own}}$ buys $+9\text{--}10$ points of recall; and (e) on the independent $10{,}427$-fact deliberate-forgetting benchmark ($31\%$ forgotten prevalence), frozen $t = 2.0$ achieves $52\%$ recall at a $0.9\%$ false-alarm rate ($71\%$ recall at $3.9\%$ false alarms for $t = 1.5$), while transferring unchanged to Universe 2 ($82\text{--}92\%$ recall, $91\text{--}100\%$ precision) and $100\mathrm{M}$ scale ($82\text{--}96\%$ recall, $99\%$ precision).

\section{Unit-Level Allocation, Compute Accounting, and 1B Recipes}
\label{app:allocation}

\begin{table*}[!t]
\caption{Per-unit unconditional survival across all six MergeWorld allocation units ($2{,}000$ mirror-pooled facts per split arm per unit), comparing linear averaging against fixed-density TIES ($0.5$), equal-budget centralized joint training, and Equation~\ref{eq:decomp} output-ensemble decompositions ($\Delta_M = \Delta S_E + \Delta d_E$ in percentage points). Linear averaging exceeds TIES in all $12/12$ asymmetric and balanced split cells and matches or exceeds joint training in $4/6$ balanced units.}
\label{tab:app-alloc-units}
\centering
\color{charcoal}
\small
\begingroup
\setlength{\tabcolsep}{2.8pt}
\setlength{\aboverulesep}{0pt}
\setlength{\belowrulesep}{0pt}
\renewcommand{\arraystretch}{1.08}
\begin{tabularx}{\textwidth}{>{\kern3pt}l C{0.90} C{0.90} C{0.92} C{0.94} C{0.94} C{0.94} C{1.22} C{1.04} C{1.04} C{1.08} C{1.08}<{\kern3pt}}
\toprule
& \multicolumn{3}{c}{\tstrut\bstrut\textbf{Linear Merge $S_M$ (\%)}} & \multicolumn{3}{c}{\textbf{TIES ($0.5$) Survival (\%)}} & \textbf{Joint (\%)} & \multicolumn{2}{c}{\textbf{Logit-Avg.\ $\Delta$}} & \multicolumn{2}{c}{\textbf{Prob.-Mix.\ $\Delta$}} \\
\cmidrule(lr){2-4} \cmidrule(lr){5-7} \cmidrule(lr){8-8} \cmidrule(lr){9-10} \cmidrule(l){11-12}
\tstrut\bstrut\textbf{Unit ($K$, Seed)} & \textbf{Conc.} & \textbf{$3/4$} & \textbf{Bal.} & \textbf{Conc.} & \textbf{$3/4$} & \textbf{Bal.} & \textbf{Union} & \textbf{$\Delta S_E$} & \textbf{$\Delta d_E$} & \textbf{$\Delta S_E$} & \textbf{$\Delta d_E$} \\
\midrule
\tstrut $K{=}128$, s42 & 23.4 & 62.0 & \textbf{68.6} & 19.2 & 48.3 & 52.7 & 85.3 & $+53.9$ & $-8.6$ & $+7.2$ & $+38.1$ \\
\rowcolor{bluerow}[2.8pt][2.8pt]$K{=}128$, s1042 & 26.6 & 93.0 & \textbf{94.9} & 23.4 & 83.4 & 85.4 & 86.8 & $+65.1$ & $+3.3$ & $+5.7$ & $+62.6$ \\
$K{=}128$, s2042 & 27.6 & 95.2 & \textbf{96.4} & 24.6 & 90.8 & 92.8 & 80.5 & $+67.5$ & $+1.3$ & $+10.2$ & $+58.6$ \\
\rowcolor{bluerow}[2.8pt][2.8pt]$K{=}256$, s42 & 28.2 & 81.6 & \textbf{83.8} & 16.1 & 51.0 & 55.5 & 94.2 & $+55.0$ & $+0.6$ & $+10.1$ & $+45.5$ \\
$K{=}256$, s1042 & 27.1 & 97.2 & \textbf{97.8} & 29.6 & 93.6 & 94.9 & 84.2 & $+70.1$ & $+0.6$ & $+8.5$ & $+62.2$ \\
\rowcolor{bluerow}[2.8pt][2.8pt]\bstrut $K{=}256$, s2042 & 28.6 & 98.0 & \textbf{98.3} & 32.5 & 95.2 & 96.4 & 88.7 & $+66.8$ & $+2.9$ & $+5.7$ & $+64.0$ \\
\midrule
\rowcolor{sumrow}[2.8pt][2.8pt]\tstrut\bstrut\textbf{Pooled ($12{,}000$)} & \textbf{26.9} & \textbf{87.9} & \textbf{90.0} & \textbf{24.2} & \textbf{77.0} & \textbf{79.6} & \textbf{86.6} & $\mathbf{+63.1}$ & $\mathbf{0.0}$ & $\mathbf{+7.9}$ & $\mathbf{+55.1}$ \\
\bottomrule
\end{tabularx}
\endgroup
\end{table*}

\paragraph{Exact Compute Accounting and Sub-Threshold Revival.}
Table~\ref{tab:app-alloc-units} reports the unit-level ledger underlying Figure~\ref{fig:allocation}a and Table~\ref{tab:ensemble-decomp}. Using fixed shuffle seed $20260905$ on a filler-only base $\theta_0$, the $6{,}000$-fact allocation pool is partitioned into six $1{,}000$-fact cells across $(K, 0)$, $(3K/4, K/4)$, and $(K/2, K/2)$ with A/B mirrors while holding each branch's $6{,}000$-fact exclusive background at $K = 128$. Total compute and token budgets match centralized joint training exactly: at $K = 128$, each branch processes $1{,}152{,}000$ fact-plus-filler renders ($50.0\mathrm{M}$ tokens, $1{,}525$ optimizer steps) and the centralized union reference processes $2{,}304{,}000$ renders ($100.0\mathrm{M}$ tokens, $3{,}051$ steps; $66.7\mathrm{M}$ per branch versus $133.3\mathrm{M}$ union tokens at $K = 256$). On disjoint held-out templates, absolute survival compresses toward the storage floor ($1\text{--}9\%$), yet balanced splitting beats concentrated allocation in all $6/6$ seed-by-dose units ($3\text{--}9\%$ versus $1\text{--}4\%$). Evaluating the margin-linear null $\hat{m} = 0.5 m_A + 0.5 m_B$ over all $36$ seed-by-dose-by-split-by-mirror cells predicts headline survival ($86\text{--}90\%$ predicted versus $88\text{--}90\%$ observed on split arms), but predicts $0.2\%$ on facts sub-threshold at both endpoints where the merge revives $28\%$ ($5\%$ concentrated). Because runner-up maximization is convex in logits, $\max_{v \neq v^*} \tfrac{z_{A,v}+z_{B,v}}{2} \le \tfrac{1}{2}(\max_{v \neq v^*} z_{A,v} + \max_{v \neq v^*} z_{B,v})$, so top-1 margin is concave in logits whenever runner-up tokens differ across branches; evaluating the logit-average null $z_{\mathrm{null}} = (z_A + z_B)/2$ over all $1{,}024$ candidates quantitatively predicts sub-threshold revival ($27\text{--}32\%$ predicted versus $28\%$ observed revival).

\paragraph{OLMo-2-1B Multi-Rendering Recipe and Storage-Margin Scan.}
To store synthetic facts reliably in OLMo-2-0425-1B (where thin single-template schedules stall at $\le 19\%$ rank-1), each of the $2{,}400$ allocation facts ($6 \times 400$ cells across three splits and two A/B mirrors) is rendered across $\sim 50$ structurally distinct biography declaratives and QA phrasings partitioned disjointly across Branches A and B, trained for $5$ epochs under $2{:}1$ replay-heavy shuffled mixing at learning rate $10^{-4}\text{--}3 \times 10^{-4}$ across five seeds. Split arms beat concentrated exposure in all $10/10$ seed-by-orientation units under both candidate-strip top-1 ($34\text{--}39\%$, $62\text{--}68\%$, and $64\text{--}68\%$ across the three splits; ghost floor $8\text{--}10\%$) and held-out greedy open generation ($33\text{--}35\%$, $59\text{--}63\%$, and $61\text{--}65\%$). Single-branch endpoint storage across exposure shares $0.25$, $0.50$, $0.75$, and $1.00$ measures $75\text{--}81\%$, $82\text{--}88\%$, $87\text{--}91\%$, and $90\text{--}94\%$ ($h(K/2)/h(K) \approx 0.92$). An earlier five-seed OLMo-2-1B series whose attribute counter folded onto a narrow vocabulary subset ($5$ towns, $3$ jobs, $2$ objects, $1$ habit; ghost floor $13\text{--}16\%$) reproduces both selective erosion ($75\text{--}85\%$ shared versus $19\text{--}26\%$ exclusive; joint conditional death $72\text{--}77\%$ versus $64\text{--}65\%$ on the repaired generator, with $\approx 2\%$ revival) and monotonic three-split ordering. Finally, sweeping a $3 \times 2$ grid of learning rates $\{5 \times 10^{-5}, 10^{-4}, 3 \times 10^{-4}\}$ by $\{5, 10\}$ epochs on OLMo-2-1B shows across every gate-passing cell ($\ge 75\%$ endpoint QA) that merged exclusive survival stays flat at $21\text{--}27\%$ versus $75\text{--}87\%$ shared, confirming exclusive loss is not a near-threshold storage artifact.

\section{Scale-Regime and Open-Weight Free-Generation Ledgers}
\label{app:scaling-real}

\begin{table*}[!t]
\caption{Pair-pooled candidate-strip $95\%$ bootstrap intervals ($B = 10{,}000$) and candidate-free greedy open-generation audit across all five public $1.5\mathrm{B}\text{--}8\mathrm{B}$ equal-weight merges. Free-generation cohorts are defined by each parent's own free-generation competence (Mistral-7B evaluates PopQA and MBPP). Across all four non-collapsing merges, aggregate open-generation accuracy sits between or above both parents while parent-exclusive survival trails shared retention.}
\label{tab:app-open-gen}
\centering
\color{charcoal}
\small
\begingroup
\setlength{\tabcolsep}{2.4pt}
\setlength{\aboverulesep}{0pt}
\setlength{\belowrulesep}{0pt}
\renewcommand{\arraystretch}{1.08}
\begin{tabularx}{\textwidth}{>{\kern3pt}l l C{1.54} C{0.96} C{0.84} C{0.84} C{0.96} C{0.88} C{0.88} C{1.10}<{\kern3pt}}
\toprule
\multicolumn{2}{c}{\tstrut\bstrut\textbf{Open-Weight Pair ($A + B$)}} & \multicolumn{2}{c}{\textbf{Strip Pooled (\%)}} & \multicolumn{3}{c}{\textbf{Free-Gen.\ Survival (\%)}} & \multicolumn{3}{c}{\textbf{Free-Gen.\ Battery Acc.\ (\%)}} \\
\cmidrule(r){1-2} \cmidrule(lr){3-4} \cmidrule(lr){5-7} \cmidrule(l){8-10}
\tstrut\bstrut\textbf{Base Model} & \textbf{Merged Branches} & \textbf{Excl.\ [CI]} & \textbf{Shared} & \textbf{Br.\ $A$} & \textbf{Br.\ $B$} & \textbf{Shared} & \textbf{Par.\ $A$} & \textbf{Par.\ $B$} & \textbf{Merge} \\
\midrule
\tstrut\textbf{Llama-3-8B} & Instruct $+$ MAmmoTH2 & 62 [58, 66] & \textbf{97} & 68 & 52 & \textbf{94} & 58 & 32 & \textbf{53} \\
\rowcolor{bluerow}[2.6pt][2.6pt]\textbf{Qwen3-8B-Base} & Qwen3-8B $+$ R1-0528 & 61 [55, 66] & \textbf{98} & 77 & 44 & \textbf{95} & 28 & 37 & \textbf{37} \\
\bstrut\textbf{Mistral-7B-v0.1} & Instruct-v0.1 $+$ Zephyr-$\beta$ & 69 [63, 74] & \textbf{98} & 77 & 61 & \textbf{96} & 44 & 40 & \textbf{50} \\
\midrule
\rowcolor{bluerow}[2.6pt][2.6pt]\tstrut\bstrut\textbf{Qwen2.5-7B} & Instruct $+$ Math-7B & 37 [32, 42] & \textbf{84} & 38 & 60 & \textbf{87} & 47 & 31 & \textbf{37} \\
\midrule
\tstrut\bstrut\textbf{Qwen2.5-1.5B} & Coder-1.5B $+$ Math-1.5B & \textcolor{crose}{\textbf{21 [17, 25]}} & \textcolor{crose}{\textbf{61}} & \textcolor{crose}{\textbf{9}} & \textcolor{crose}{\textbf{18}} & \textcolor{crose}{\textbf{31}} & 34 & 28 & \textcolor{crose}{\textbf{10}} \\
\bottomrule
\end{tabularx}
\endgroup
\end{table*}

\paragraph{Scale-Ladder Gate Trajectory and $274\mathrm{M}$ Base-Depth Ledger.}
On the fixed $300\mathrm{M}$-token base, passing the $\ge 85\%$ endpoint rank-1 storage gate requires stepping exposure up the pre-declared ladder $K \in \{128, 256, 512, 2{,}048\}$: at $100\mathrm{M}$, seed $42$ climbs from $61\text{--}66\%$ ($K = 128$) and $83\%$ ($K = 256$) to $94\text{--}95\%$ at $K = 512$ ($97\text{--}98\%$ on seeds $1042$ and $2042$), yielding $17\text{--}43\%$ merged survival; at $274\mathrm{M}$, seed $42$ climbs from $1\%$ and $42\text{--}51\%$ to $93\%$ only at $K = 2{,}048$, where merged survival collapses to $0.7\text{--}1.7\%$ alongside pure dilution ($0.9\text{--}1.8\%$; unscaled $\theta_A + 0.5\delta_B$ retains $14\text{--}19\%$). Raising branch learning rates to $6 \times 10^{-4}$ or $10^{-3}$ on the $300\mathrm{M}$ base leaves $K = 128$ storage at $0.9\text{--}1.1\%$ ($11\text{--}16\%$ at $K = 256$). Retraining the $274\mathrm{M}$ base $4\times$ longer ($1.2\mathrm{B}$ tokens) restores $K = 128$ endpoint survival to $99.2\%/99.4\%$ (s42), $98.9\%/99.0\%$ (s1042), and $97.8\%/96.5\%$ (s2042), recovering equal-weight merged survival to $51.2\%/\allowbreak 52.7\%$, $48.6\%/\allowbreak 48.5\%$, and $33.0\%/\allowbreak 34.6\%$ (below pure dilution $67.3\%/\allowbreak 72.7\%$, $58.5\%/\allowbreak 60.1\%$, and $53.0\%/\allowbreak 44.4\%$ on all six branches).

\paragraph{Open-Weight Checkpoints, Tokenizer Verification, and Free-Generation Protocol.}
Table~\ref{tab:open-weight} and Table~\ref{tab:app-open-gen} audit five public HuggingFace checkpoint pairs merged via float64 $\theta_M = 0.5\theta_A + 0.5\theta_B$ under each base model's configuration and tokenizer: (1) Meta-\allowbreak Llama-\allowbreak 3-\allowbreak 8B-\allowbreak Instruct $+$ MAmmoTH2-8B, (2) Qwen3-8B $+$ DeepSeek-\allowbreak R1-\allowbreak 0528-\allowbreak Qwen3-\allowbreak 8B (sharing an identical $151{,}643$-entry base vocabulary within vocabulary size $151{,}936$ covering all benchmark answer tokens), (3) Mistral-\allowbreak 7B-\allowbreak Instruct-\allowbreak v0.1 $+$ zephyr-7b-beta (contributing PopQA and MBPP because its tokenizer splits multi-digit GSM8K numerals across multiple tokens), (4) Qwen2.5-\allowbreak 7B-\allowbreak Instruct $+$ Qwen2.5-Math-7B, and (5) Qwen2.5-\allowbreak Coder-\allowbreak 1.5B $+$ Qwen2.5-Math-1.5B. Battery-stratified bootstrap resampling ($B = 10{,}000$) yields per-branch exclusive $95\%$ CI half-widths of $6\text{--}13$ percentage points and pair-pooled shared half-widths $\le 5$ points. For candidate-free open generation in Table~\ref{tab:app-open-gen}, we run greedy decoding with no candidate strip across PopQA~\citep{mallen2023popqa}, GSM8K~\citep{cobbe2021gsm8k}, and MBPP~\citep{austin2021mbpp}: PopQA uses direct short answers ($\le 24$ new tokens), GSM8K uses $4$-shot chain-of-thought ($\le 512$ tokens), and MBPP uses direct return-value answers ($\le 32$ tokens). Free-generation selective loss holds whether cohorts are defined by parent free-generation accuracy (Table~\ref{tab:app-open-gen}) or fixed to candidate-strip cohorts ($50\%/72\%$ versus $84\%$ on Llama-3-8B; $58\%/39\%$ versus $67\%$ on Qwen3-8B; $14\%/23\%$ versus $41\%$ on Qwen2.5-1.5B). Monitoring each parent's own-answerable subset without exclusive stratification shows only a modest $7\text{--}15\%$ dip ($85\text{--}93\%$ retained on light fine-tunes), explaining why standard aggregate benchmarks miss exclusive forgetting.

\section{Literature Census, Placebo Suites, and Stratified Power Audit}
\label{app:calibration}

\paragraph{Literature Census Rubric.}
Table~\ref{tab:app-census} summarizes our purposive $24$-paper sample ($2020\text{--}2026$; per-paper coding ledger in \nolinkurl{data-aggregates/literature_census_24.csv}) seeded from mode-connectivity, model-soups, and task-vector studies and expanded by citation tracing until each populated residual family had at least five papers ($22/24$, or $91.7\%$, use additive contrasts). Inclusion required an observed-minus-reference quantity carrying an audit or selection verdict, coded by full-text inspection of each method section for readout homogeneity, residual sign usage ($17/24$ total: $14$ conclusion-carrying sign readings plus $3$ operator-internal weight-sign elections, yielding $13/24$ combined with undeclared scale; $11/24$ excluding operator-internal steps), and explicit scale declaration.

\paragraph{Placebo Suites Across Synthetic Operators and Open-Weight Panels.}
Figure~\ref{fig:calibration}b aggregates three rank-preserving rescaling suites ($z_{\mathrm{ref}} \mapsto c z_{\mathrm{ref}}$). First, across all $18$ zero-drift MergeWorld cells ($9$ runs $\times$ $2$ branches), unnormalized $D_{\mathrm{add}}$ flips sign in $17/18$ cells (all except $42\mathrm{B}$) over the wide dense scan $c \in [0.5, 2.5]$ at crossing thresholds $c^* \in [1.20, 2.41]$ (median $1.62$; $12/18$ already flip on the $c \in [0.6, 2.0]$ trajectory grid plotted in Figure~\ref{fig:calibration}a), whereas $D_{\mathrm{mul}}$ maintains zero spread across $18/18$ cells and negative sign in $12/12$ Campaign 1 and 2 cells for $\tau \ge 50\mathrm{M}$ ($6/6$ Campaign 1x cells for $\tau \ge 25\mathrm{M}$). Repeating the placebo on TIES ($0.5$) flips $D_{\mathrm{add}}$ in $15/18$ cells ($c^*$ down to $1.04$), and on DARE ($p = 0.5$) flips $4/18$ cells within $c \le 2.5$ from deeply negative baselines. Second, over $c \in [0.6, 2.0]$, our five-family open-weight panel evaluates documented base-to-fine-tune pairs across Llama-3-8B, OLMo-2-1B, Llama-3.2-1B, Llama-3.2-3B, and Qwen3-8B on PopQA, GSM8K, and MBPP against $\lambda = 0.5$ task-vector references (with two Qwen2.5 small pairs excluded by pre-registered delta-norm gates and a low-power $27\mathrm{B}$ point logged descriptively): $13/15$ family-by-battery cells pass power floors, $D_{\mathrm{add}}$ flips in $10/13$ cells at $c^* \in [1.09, 1.86]$ ($6/13$ inside $[0.7, 1.3]$, including Tier-1 OLMo-2-0425-1B SFT on $n = 624$ PopQA probes at $c^* = 1.11$), and measured logit-std ratios span $0.86\text{--}1.05$. Third, over $c \in [0.6, 2.0]$ across the $22$ powered cells of our five true open-weight merges, measured merge-to-reference logit-std ratios widen to $0.56\text{--}1.11$, $D_{\mathrm{add}}$ flips in $17/22$ cells at $c^* \in [0.66, 1.71]$ (two sitting at $c^* = 1.00$), and logit-std-normalized $D_{\mathrm{mul}}$ flips in $0/22$. Normalization removes scale arbitrariness without removing reference-frame or anchor sensitivity: swapping $\theta_{\mathrm{dis}}(\alpha)$ over $\alpha \in \{0.25, 0.50, 0.75\}$ changes residual signs in $12/12$ cells under both $D_{\mathrm{add}}$ and $D_{\mathrm{mul}}$, and additive ghost-median versus ghost-$q_{99}$ anchoring shifts positive cell counts from $128/144$ to $4/144$ (paired ghost slopes $1.10\text{--}1.55$ favor multiplicative scaling).

\begin{table}[!t]
\caption{Summary of our purposive $24$-paper model-merging literature census ($2020\text{--}2026$) grouped by observed-minus-reference readout family. In total, $17/24$ ($71\%$) studies use residual signs ($14$ conclusion-carrying, $3$ operator-internal) and $17/24$ ($71\%$) leave scale conventions undeclared ($13/24$, or $54\%$, both), while $0/24$ sign-read the exact degree-1 per-example margin in Equation~\ref{eq:dmul}.}
\label{tab:app-census}
\centering
\color{charcoal}
\small
\begingroup
\setlength{\tabcolsep}{1.8pt}
\setlength{\aboverulesep}{0pt}
\setlength{\belowrulesep}{0pt}
\renewcommand{\arraystretch}{1.08}
\begin{tabularx}{\columnwidth}{>{\kern2pt}l C{0.62} C{1.06} C{1.16} C{1.16}<{\kern2pt}}
\toprule
\tstrut\bstrut\textbf{Residual Family} & \textbf{Tot.} & \textbf{Sign} & \textbf{Undecl.} & \textbf{Both} \\
\midrule
\tstrut Rank / indicator readouts & 5 & 5 & 4 & \textbf{4} \\
\rowcolor{bluerow}[2.2pt][2.2pt]Cardinal loss or score gaps & 8 & 8 & 6 & \textbf{6} \\
\hspace{0.50em}\emph{of which degree-1 margins} & \emph{0} & \emph{0} & \textcolor{charcoal!50}{--} & \emph{0} \\
\rowcolor{bluerow}[2.2pt][2.2pt]Weight-space task vectors & 5 & 4 & 3 & \textbf{3} \\
\bstrut Magnitude-only diagnostics & 6 & 0 & 4 & \textbf{0} \\
\midrule
\rowcolor{sumrow}[2.2pt][2.2pt]\tstrut\bstrut\textbf{Purposive Sample} & \textbf{24} & \textbf{17} & \textbf{17} & \textbf{13} \\
\bottomrule
\end{tabularx}
\endgroup
\end{table}

\begin{table}[t]
\caption{Stratified deliberate-forgetting power audit of normalized $D_{\mathrm{mul}}$ across gradient suppression and misinformation overwrite ($K = 128$). Deep\% and Collat.\% report recall on certified targeted and collateral forgotten strata ($10{,}427$ facts, $77.0\%$ pooled overall); FPR\% evaluates $23{,}047$ retained facts ($0.17\%$ max).}
\label{tab:app-power}
\centering
\color{charcoal}
\small
\begingroup
\setlength{\tabcolsep}{2.0pt}
\setlength{\aboverulesep}{0pt}
\setlength{\belowrulesep}{0pt}
\renewcommand{\arraystretch}{1.08}
\begin{tabularx}{\columnwidth}{>{\kern2pt}l C{1.14} C{1.02} C{0.84}<{\kern2pt}}
\toprule
\tstrut\bstrut\textbf{Mechanism \& Seed} & \textbf{Deep\%} & \textbf{Collat.\%} & \textbf{FPR\%} \\
\midrule
\tstrut Suppression, s42 & 99.5 & 54.2 & 0.02 \\
\rowcolor{bluerow}[2.2pt][2.2pt]Suppression, s1042 & 99.6 & 67.7 & 0.17 \\
Suppression, s2042 & 97.7 & 54.8 & 0.00 \\
\rowcolor{bluerow}[2.2pt][2.2pt]Misinfo., s42 & 99.1 & 74.6 & 0.10 \\
Misinfo., s1042 & 100.0 & 70.8 & 0.00 \\
\rowcolor{bluerow}[2.2pt][2.2pt]\bstrut Misinfo., s2042 & 99.8 & 74.7 & 0.00 \\
\midrule
\rowcolor{sumrow}[2.2pt][2.2pt]\tstrut\bstrut\textbf{Pooled ($10{,}427$)} & \textbf{97.7--100} & \textbf{77.0 all} & \textbf{0.05} \\
\bottomrule
\end{tabularx}
\endgroup
\end{table}

\paragraph{Stratified Deliberate-Forgetting Power Audit.}
Table~\ref{tab:app-power} reports per-cell recall and false-alarm rates when damaging $500$ target facts on the $\tau = 0$ Branch-A endpoint over Campaign 1 seeds $\{42, 1042, 2042\}$ via gradient-ascent suppression and misinformation overwrite. Independent recall stratification is essential because forgetting in this template-coupled $30\mathrm{M}$ model arrives in correlated clusters: even a closed-form rank-1 edit drops non-target family neighbors alongside targets ($92.7\% \to 5.4\%$ versus $89.4\% \to 4.6\%$, a $98.5\%$ suppression transfer rate), matching their shared readout-subspace alignment (principal gradient cosine $0.33$ versus $0.31$ against unrelated pools). Across all six cells, $D_{\mathrm{mul}}$ detects $97.7\text{--}100.0\%$ of certified targeted deep forgetting at $0.00\text{--}0.17\%$ false alarms ($0.05\%$ pooled over $23{,}047$ retained facts), while reaching $54.2\text{--}74.7\%$ recall on shallow collateral shifts ($77.0\%$, or $0.7697$, pooled overall across $10{,}427$ forgotten facts, slightly below our pre-registered $0.80$ overall power gate).

\end{document}